\documentclass[a4paper,fleqn]{cas-sc}

\usepackage[authoryear]{natbib}
\usepackage{booktabs}
\usepackage{amsmath}
\usepackage{graphicx}
\usepackage{tikz}
\usetikzlibrary{arrows.meta,calc}

\newcommand{\Tmap}{\mathbf{T}_{\mathrm{map}}}
\newcommand{\dax}{\delta_{\mathrm{ax}}}
\newcommand{\dlat}{\delta_{\mathrm{lat}}}
\newcommand{\dsem}{\delta_{\mathrm{sem}}}
\newcommand{\sr}{\sigma_{23}}
\newcommand{\releaseurl}{\url{https://github.com/ThoughtToTorque/alk-retarget-anon}}

\begin{document}
\let\WriteBookmarks\relax

\ExplSyntaxOn
\cs_set:Npn \__reset_tbl:
{
  \tl_set:Nn \l_tbl_pos_tl { tbp }
  \tl_set:Nn \l_tbl_cols_tl { 1 }
  \tl_set:Nn \l_tbl_align_tl { \centering }
  \skip_set:Nn \l_tbl_abovecap_skip { 4pt }
  \skip_set:Nn \l_tbl_belowcap_skip { 0pt }
  \skip_set:Nn \l_tbl_abovetbl_skip { 4pt }
  \skip_set:Nn \l_tbl_belowtbl_skip { 4pt }
}
\cs_set:Npn \__reset_fig:
{
  \tl_set:Nn \l_fig_pos_tl { htbp }
  \tl_set:Nn \l_fig_cols_tl { 1 }
  \tl_set:Nn \l_fig_align_tl { \raggedleft }
  \skip_set:Nn \l_fig_abovecap_skip { 4pt }
  \skip_set:Nn \l_fig_belowcap_skip { 4pt }
  \skip_set:Nn \l_fig_abovefig_skip { 4pt }
  \skip_set:Nn \l_fig_belowfig_skip { 4pt }
}
\ExplSyntaxOff

\renewcommand{\topfraction}{0.92}       %
\renewcommand{\bottomfraction}{0.55}
\renewcommand{\textfraction}{0.06}      %
\renewcommand{\floatpagefraction}{0.90} %
\renewcommand{\dbltopfraction}{0.92}
\renewcommand{\dblfloatpagefraction}{0.90}
\setcounter{topnumber}{4}
\setcounter{bottomnumber}{2}
\setcounter{totalnumber}{6}
\setcounter{dbltopnumber}{3}

\shorttitle{One-shot contact-rich manipulation via keypoint-anchored retargeting}
\shortauthors{X. Deng et~al.}

\title[mode = title]{One-shot contact-rich manipulation via keypoint-anchored retargeting}

\author[1,2]{Xinjian Deng}

\author[1]{Jianhua Liu}

\author[2]{Haozhe Wang}
\cormark[1]
\ead{wang_haozhe@u.nus.edu}

\author[2]{Huishi Huang}

\author[1]{Hao Gong}

\author[2]{Marcelo H. Ang Jr.}

\affiliation[1]{organization={School of Mechanical and Vehicle Engineering,
                Beijing Institute of Technology},
            city={Beijing},
            postcode={100081},
            country={China}}

\affiliation[2]{organization={Department of Mechanical Engineering,
                National University of Singapore},
            city={Singapore},
            postcode={117608},
            country={Singapore}}

\cortext[1]{Corresponding author.}

\ExplSyntaxOn
\RenewDocumentCommand \printorcid { }
{
  \seq_if_empty:NF \g_stm_orcid_seq
  {
    \group_begin:
      \tex_let:D \thefootnote \relax \footnotetext
      {
        \raggedright
        \textsc{orcid}(s):\c_space_token
        \seq_use:Nn \g_stm_orcid_seq { ;~ }
      }
    \group_end:
  }
}
\ExplSyntaxOff

\begin{abstract}
Retargeting a demonstrated manipulation skill to a new scene requires
millimeter-level precision even though the object's appearance, scale and
pose have all changed---the situation of one-shot robot programming on
short-batch lines, where a fixture is rebuilt every few days and no data
budget exists to retrain a policy. We present a retargeting method
that consumes one demonstration and trains nothing. It separates what is
visually ambiguous from what is computable: a vision--language model answers
a few multiple-choice questions---chiefly, which two of the points marked on
the image are the object's axial endpoints---and once those answers are
fixed, the object's six-degree-of-freedom pose follows in closed form from
four keypoints built from the segmentation mask and depth image. A bounded
registration refines the pose and admittance control absorbs the residual
contact error. On a five-task simulation benchmark the pipeline succeeds in
81\% of 300 trials given correct discrete answers, and in 68\% with the open
model Qwen3-VL-32B answering them, against 45\% for a mark-based and 23\%
for a constraint-writing baseline on the same scenes; on a second model
family the lead over the mark-based baseline disappears, so it is a property
of the model as much as of the interface. On a physical UR3 arm the pipeline
completes 34 of 50 rollouts across five contact-rich tasks. Because success
rests on a handful of countable answers, a deployment can be checked in
advance: about 60 offline queries per task separated the two models tested
before any rollout.
\end{abstract}

\begin{keywords}
one-shot imitation \sep contact-rich manipulation \sep vision--language models
\sep keypoint retargeting \sep pose identifiability \sep admittance control
\end{keywords}

\maketitle

\section{Introduction}\label{sec:intro}

\begin{figure}
  \centering
  \input{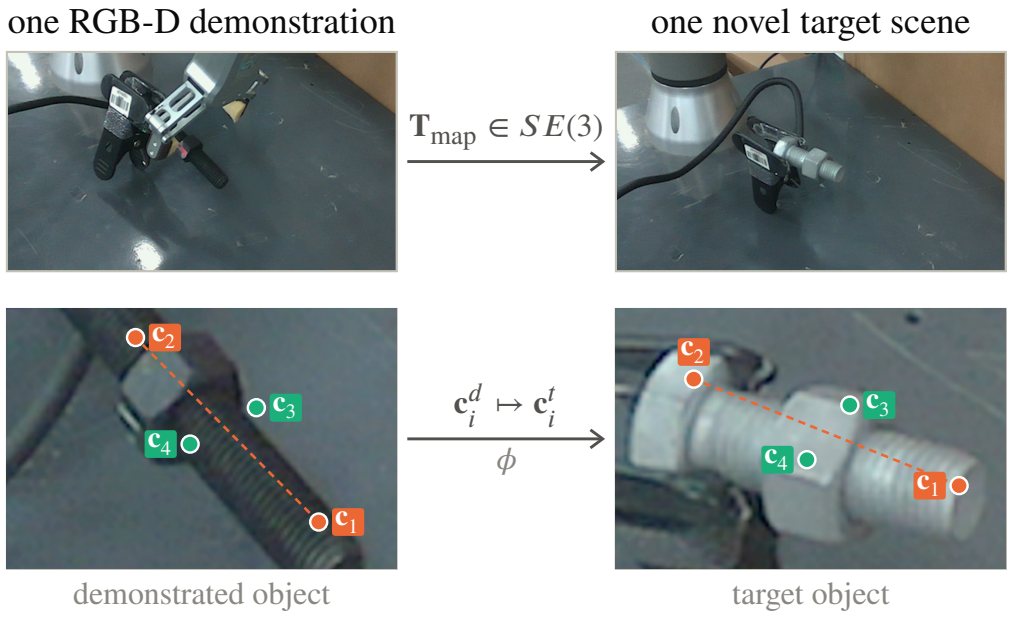}
  \caption{Problem setting. One RGB-D demonstration (left) must be
  transferred to a novel target scene (right) by estimating a single rigid
  map $\Tmap\in SE(3)$; the object instance changes in appearance, scale,
  position and pose, no demonstration is collected in the target scene, and
  no policy is trained. Close-ups: the demonstrated and target objects of the
  bolt-loosening task, with the four ALK keypoints of
  Section~\ref{sec:alk}---axial endpoints $\mathbf{c}_1,\mathbf{c}_2$
  (orange) and lateral centroids $\mathbf{c}_3,\mathbf{c}_4$ (green)---whose
  ordered correspondence, fixed by the discrete answers $\phi$, is what the
  map is solved from.}
  \label{fig:setting}
\end{figure}

Contact-rich manipulation skills---twisting a bottle cap, opening a carton
flap, loosening a bolt---demand millimeter-level geometric precision under
occlusions and appearance changes. One-shot demonstration is an attractive
programming interface for such tasks, but reproducing a demonstrated
trajectory in a new scene is hard (Fig.~\ref{fig:setting}):
the target object's appearance, scale, and pose may all differ from the
demonstration's.

On a short-batch line the same fixture is rebuilt every few days; each
rebuild moves the parts by centimeters while leaving the skill unchanged, so
the cost is engineer time---re-teaching waypoints, re-tuning approach
offsets, re-verifying contact---not data. A method that consumes one
demonstration and recovers the rigid map to the new placement replaces that
re-teaching with a single recording, and returns a transform an engineer can
inspect and bound rather than a policy that has to be trusted.

Existing approaches to this mapping face a precision--generality trade-off.
End-to-end visuomotor policies \citep{diffusion_policy, peract, rt1, rt2,
octo, openx} and large-scale generalist systems \citep{robocat} achieve broad
task coverage but provide no geometric precision guarantees and require
substantial training data; in the sparse-data regime a diffusion policy has
been shown to recall the training action sequence nearest the observation
rather than to generalize \citep{he2025demystifying}.
Foundation-model-driven approaches---VoxPoser \citep{voxposer}, ReKep
\citep{rekep}, MOKA \citep{moka}, KITE \citep{kite}---exploit semantic
priors but remain brittle when the perception-to-action mapping
must be accurate to the millimeter, because they entangle semantic reasoning
with continuous geometric computation. Geometry-only methods such as ICP
\citep{besl1992icp} are deterministic but fail under appearance variation and
locally ambiguous geometry.

For single-object retargeting, the error between
demonstration and target separates into (i) a \emph{small finite
set of discrete visual ambiguities}---which endpoint is which, which lateral
side, where to grasp---and (ii) a \emph{continuous geometric residual} that
is analytically solvable once the discrete correspondences are fixed. This
suggests a two-stage design: use a vision--language model (VLM) \emph{only}
for bounded classification over indexed candidates, then solve the continuous
alignment in closed form. Querying a VLM as a bounded classifier over marks
drawn on the image is MOKA's published interface \citep{moka}, not ours; what
this article adds is the question put to that classifier. MOKA asks which
marks are the grasp and function keypoints, ReKep asks the model to write
constraint functions over proposed keypoints; we ask which two marks are the
object's axial endpoints, from which a full 6-DoF map follows in closed
form.

This article makes three contributions:

\begin{enumerate}
\item \textbf{A discrete--continuous decomposition built on an
endpoint-identity question.} One-shot retargeting is split into a few
multiple-choice visual questions, which a vision--language model answers as a
classifier over indexed candidates, and a continuous alignment that is
closed-form once they are fixed. The new element is the question: two
endpoint indices determine a full 6-DoF map directly, where a selected grasp
mark plus a function mark fix a point and a direction, and a relational-constraint program, as
expressive as ours given correct correspondences, is one no tested model
populates correctly.
\item \textbf{The Axis-Lateral Keypoint (ALK) construction with
conditioning-adaptive bounded registration.} Four keypoints computed from the
masked RGB-D point cloud, with no learned features and no category-level
model, anchor the closed-form alignment. A registration stage measures the
conditioning that governs the Procrustes perturbation scaling of
\citet{soderkvist1993} and widens the search only about the axis that scaling
leaves free.
\item \textbf{Identifiability conditions with runtime-checkable margins.}
Two margin conditions make the ALK quadruple determine the pose, in the
noise-free case, uniquely up to the object's symmetry stabilizer---the part
of the pose no geometric keypoint scheme can label. Both margins are computed
at runtime from the masked RGB-D point cloud, so the system can check its own
applicability before executing.
\end{enumerate}

The comparisons, ablations and error-attribution tests are carried out on a
paired-seed simulation benchmark of five geometry-matched \emph{analogues} of
the hardware tasks (Section~\ref{sec:sim}), because the hardware sample size
cannot support them. Section~\ref{sec:real} reports the pipeline on a UR3,
and Sections~\ref{sec:realvlm}--\ref{sec:generality} put open VLMs behind our
pipeline, a coordinate-interface ablation, a mark-based MOKA baseline and a
constraint-authoring ReKep baseline, on two model families.

\section{Related work}\label{sec:related}

\paragraph{Foundation models for manipulation}
LLMs and VLMs have been used for high-level task planning and skill
invocation \citep{saycan, palme, cap}, and for reliability-oriented
industrial decision making \citep{xia2024tii}. VoxPoser \citep{voxposer}
translates language into 3D value maps; ReKep \citep{rekep} synthesizes
relational keypoint constraints over proposed keypoints; MOKA \citep{moka}
uses mark-based visual prompting to select manipulation-relevant keypoints;
KITE \citep{kite} grounds instructions to image keypoints and conditions
learned skills on them. VoxPoser and ReKep put the VLM in the continuous
loop---value maps in one, generated constraint functions whose costs are
continuous in the other---which couples VLM errors into the geometric
output; Section~\ref{sec:rekepreal} measures what that costs for ReKep's own
interface. MOKA does not: its thesis---that VLMs answer multiple-choice
questions better than they produce continuous-valued locations---is the same
interface argument this article relies on, and its mark-selection interface
is the published origin of the ``VLM as bounded classifier over annotated
candidates'' design. Our pipeline shares that interface class; given the
object mask, VLM error can only affect the discrete assignment, in both
systems.

What distinguishes the two is the question posed and the geometry downstream
of the answer. MOKA's representation is a set of \emph{points}: the VLM
selects from marks on the image a grasp keypoint, a function keypoint and a
target keypoint, plus waypoints on a coarse grid, from which the motion is
generated. Orientation is not absent from that representation---the
grasp$\to$function direction is a genuine rotational channel---but it is a
\emph{direction} recovered from two selected marks, quantized to the
candidate set and leaving the roll about it undetermined, rather than a
frame. We ask which two candidates are the object's \emph{axial endpoints}:
two indices determine the ALK frame, a closed-form 6-DoF rigid map, and a
bounded registration around it. Section~\ref{sec:mokareal} measures the two
designs head-to-head with the same open VLM behind both; with Qwen3-VL-32B
the difference is real but not uniform---one task the mark interface
wins---and Section~\ref{sec:generality} finds it does not reproduce on a
second family. KITE, by contrast, learns keypoint-conditioned policies from
demonstrations; our pipeline trains nothing and constructs its candidates
purely from mask geometry.

\paragraph{One-shot imitation and retargeting}
Learning from demonstration is surveyed in \citet{argall2009survey} and
\citet{ravichandar2020survey}. One-shot imitation under domain shift has been
addressed via meta-learning \citep{yu2018oneshot}, contrastive
representations \citep{tcn}, transformers \citep{dasari2021one_shot}, and
visual pretraining \citep{r3m}; recent work tackles transfer to unseen tasks
\citep{osviwm}, mismatched human-to-robot execution \citep{rhyme2025},
bimanual skills from one human video \citep{yoto2025}, and multi-step
pick-and-place from a single demonstration \citep{lu2025scirep}. Unlike
these, our method trains nothing: it builds a compact geometric description
from one demonstration and uses the VLM only to resolve discrete
correspondences.

\paragraph{Vision--language--action models}
Generalist vision--language--action (VLA) policies such as $\pi_{0.5}$
\citep{black2025pi05} represent a different operating point: broad task
coverage acquired through large-scale training and, for a new benchmark
domain, per-domain finetuning on demonstration data. Recent evaluation
studies under perturbed protocols temper the headline numbers
\citep{zhou2025liberopro}. Our method occupies the opposite corner of the
trade-off: exactly one demonstration, no training of any kind, and an
interpretable rigid map, with a conditioning number that scales its
sensitivity to keypoint noise, rather than a policy. We return to this
comparison in Section~\ref{sec:discussion}; we do not claim task coverage
comparable to a VLA, only a better precision-per-demonstration operating
point within our stated scope.
Decomposition is also used \emph{inside} learned policies: FALCON
\citep{he2025falcon} separates locomotion from manipulation into two
visuomotor policies coordinated by a conditioning VLM, and LatentToM
\citep{he2025latent} splits each agent's representation into ego and
consensus embeddings for decentralized cooperative manipulation. Those splits
run between subsystems or agents and are themselves learned; ours runs
between the semantic and the geometric content of one rigid map, and only the
semantic side is put to a model.

\paragraph{Geometric alignment and compliance}
Rigid alignment via Kabsch/Procrustes \citep{kabsch1976, umeyama1991} and ICP
\citep{besl1992icp} are classical tools, and the sensitivity of the
orthogonal Procrustes solution to point perturbations was characterized by
\citet{soderkvist1993}. We instantiate that scaling at the ALK configuration
and---new to this work---use it at runtime to adapt the registration bounds
(Section~\ref{sec:adaptive}). Keypoints provide structured
intermediate representations \citep{keypointnet}, and category-level 6D pose
estimation offers another route \citep{nocs}. Both routes rest on
\emph{learned models}, trained per category. Our
ALK construction differs in being a deterministic \emph{construction} from
the masked point cloud---mask geometry plus depth, with no learned features
and no category-level model---making it applicable without training data. Compliance during contact is handled by admittance control
\citep{hogan1985impedance}, which regulates interaction forces while tracking
a reference motion.

\section{Method}\label{sec:method}

\subsection{Problem setting and pipeline overview}\label{sec:setting}

Given one RGB-D demonstration of a single-object manipulation skill and the
corresponding end-effector trajectory $\{\mathbf{T}^d_k\}_{k=1}^{K}$ with
$\mathbf{T}^d_k\in SE(3)$, the robot must reproduce the skill on a similar object
instance in a novel target scene. Our objective is to compute a rigid
retargeting map $\Tmap\in SE(3)$ such that
$\mathbf{T}^t_k = \Tmap\,\mathbf{T}^d_k$ reproduces the demonstrated motion.

Writing $\mathcal{P}^d \subset \mathbb{R}^3$ for the demonstration object
point cloud and $\mathcal{P}^t$ for the target cloud, retargeting must
minimize a task-alignment error
\begin{equation}
E(\mathbf{T}) \;=\; d_{\mathrm{ch}}\!\left(\mathbf{T}\cdot\mathcal{P}^d,\;
\mathcal{P}^t\right),
\label{eq:objective}
\end{equation}
where $d_{\mathrm{ch}}$ is the symmetric Chamfer distance
(Eq.~\ref{eq:chamfer}), \emph{subject to semantic consistency}: the map must
send task-relevant parts to their corresponding parts (rim to rim, head to
head), not merely minimize geometric distance. Semantic correspondence is not
observable from geometry alone; it is what the discrete variables below
encode.

\begin{figure}
  \centering
  \resizebox{\textwidth}{!}{\input{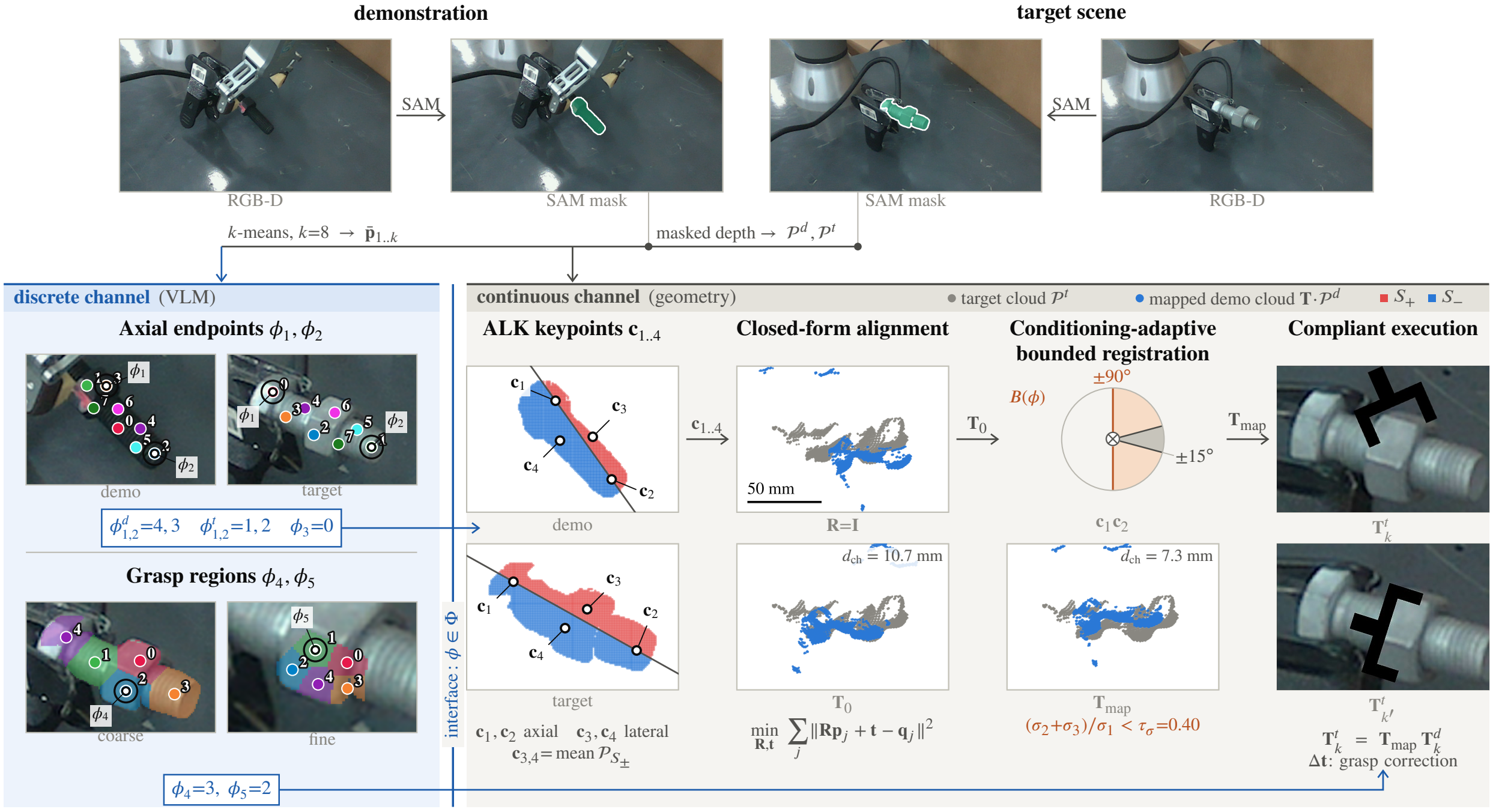}}
  \caption{Pipeline overview. SAM masks of both scenes yield indexed
  candidates ($k$-means, $k=8$) and masked clouds. Left column: all the VLM
  touches, queried for indices only---axial endpoints $\phi_1,\phi_2$ (the
  lateral swap bit $\phi_3$ is pinned by prompt, Section~\ref{sec:vlm}) and
  grasp regions $\phi_4,\phi_5$. Right band: all that comes from the masked point
  cloud---the ALK quadruple $\mathbf{c}_{1..4}$, closed-form Procrustes
  (Eq.~\ref{eq:kabsch}), conditioning-adaptive bounded registration,
  admittance-controlled execution; the disc glyph is the registration bound
  about the ALK axis, with the $\pm90^{\circ}$ sector the gate opens when the
  ALK is slender. Photographs are from a bolt-loosening run; the hardware
  markup numbers markers from $0$, so marker $j$ is index $j{+}1$ in the
  notation of Section~\ref{sec:vlm}.}
  \label{fig:pipeline}
\end{figure}

Fig.~\ref{fig:pipeline} shows the pipeline: segmentation and VLM-based
discrete disambiguation, closed-form ALK alignment with
conditioning-adaptive bounded registration, admittance-controlled execution.

\subsection{Discrete and continuous stages}\label{sec:formal}

Let $C = \{\bar{\mathbf{p}}_1, \dots, \bar{\mathbf{p}}_k\}$ be the candidate set: 3D centroids
of a $k$-means clustering ($k=8$) of the masked object pixels, averaged in
3D---a deterministic function of scene geometry given the mask, independent
of the VLM (Section~\ref{sec:seg}). The
discrete space is the product
\begin{equation}
\Phi \;=\; \Phi_1 \times \Phi_2 \times \Phi_3 \times \Phi_4 \times \Phi_5,
\label{eq:phispace}
\end{equation}
where $\Phi_1 = \Phi_2 = \{1,\dots,k\}$ index the axial endpoints,
$\Phi_3 = \{0,1\}$ is the lateral swap bit, and $\Phi_4$, $\Phi_5$ index the
coarse and fine grasp regions ($k_g = 5$ throughout). Rejecting
$\phi_1 = \phi_2$ leaves the admissible set
$\Phi^{*} = \{\phi\in\Phi : \phi_1 \ne \phi_2\}$, with
$|\Phi^{*}| = k(k-1)\cdot 2 \cdot k_g^2 = 2800$ elements:
finite and small, and it is all the discrete stage decides---every other
quantity in the pipeline is a deterministic function of
$(\phi, \text{geometry})$.

Given $\phi \in \Phi$, the ALK construction
(Section~\ref{sec:alk}) yields ordered keypoint quadruples
$\mathcal{A}^d(\phi), \mathcal{A}^t(\phi)$ on the demonstration and target.
Write
\begin{equation}
\mathbf{T}_{\mathrm{init}}(\phi) \;=\; \mathrm{Procrustes}\!\left(
\mathcal{A}^d(\phi), \mathcal{A}^t(\phi)\right)
\label{eq:tinit}
\end{equation}
for the closed-form Procrustes/Kabsch solution, and let
$B = \{(\Delta\mathbf{R}, \Delta\mathbf{t}) : |\Delta\alpha_i| \le
15^{\circ},\, |\Delta t_i| \le 20\,\mathrm{mm},\ i = 1,2,3\}$ be the
registration neighborhood, with $\Delta\alpha_i$ the extrinsic $xyz$ Euler
angles of
$\Delta\mathbf{R}$: as implemented $B$ is a per-axis \emph{box}, not a ball,
acting on the \emph{left} of the initialization
(Section~\ref{sec:align}). The continuous stage is a deterministic bounded
refinement of that initialization,
\begin{equation}
\mathbf{T}^{*}(\phi) \;=\;
\text{Refine}\big(\mathbf{T}_{\mathrm{init}}(\phi);\, E,\, B\big)
\;\in\; B \cdot \mathbf{T}_{\mathrm{init}}(\phi),
\label{eq:tstar}
\end{equation}
where $\text{Refine}$ descends the Chamfer objective
\eqref{eq:objective} over the compact set
$B \cdot \mathbf{T}_{\mathrm{init}}(\phi)$ by the first-improvement
coordinate descent specified in Section~\ref{sec:align}. Two properties of
$\text{Refine}$ are used below and neither is global optimality: it never
leaves $B \cdot \mathbf{T}_{\mathrm{init}}(\phi)$, and it never increases
$E$ above the initialization's value. There are no
learned components, and the pipeline is deterministic given its inputs:
reruns reproduce the same map bit for bit. In the baseline system $B$ is the
fixed set above, as in the hardware study; under the adaptive extension of
Section~\ref{sec:adaptive} it becomes $B(\phi)$, a function of the
conditioning of $\mathcal{A}^d(\phi)$. Both are compact, which is all the
analysis below uses.

The full problem is the mixed program
\begin{equation}
\min_{\phi \in \Phi^{*},\; \mathbf{T} \in SE(3)} \; E(\mathbf{T})
\quad \text{s.t.} \quad \mathbf{T} \in B \cdot \mathbf{T}_{\mathrm{init}}(\phi),
\tag{MP}\label{eq:mp}
\end{equation}
whose constraint is what carries the semantic side condition of
Section~\ref{sec:setting}: $\phi$ fixes the ordered keypoint correspondence,
$\mathbf{T}_{\mathrm{init}}(\phi)$ is the pose that correspondence implies,
and $B$ confines the search to its neighborhood. On a near-symmetric object
poses separated by nearly a half-turn are almost indistinguishable in Chamfer
distance, so the constraint, not the objective, carries the semantics.

The pipeline is \emph{not} coordinate minimization of \eqref{eq:mp}. The VLM
\emph{estimates} $\phi$ by classification, from image evidence that $E$
cannot express, and only the continuous stage descends $E$, returning
$\mathbf{T}^{*}(\hat\phi)$. Program \eqref{eq:mp} is the specification the
pipeline targets, not a problem it solves: a one-pass estimate-then-refine
heuristic in which $\phi$ selects the basin the continuous solver is confined
to and $B$ bounds it. Section~\ref{sec:adaptive} makes $B$ a function of
measurable conditioning; Section~\ref{sec:analysis} analyzes the error
structure of \eqref{eq:mp}.

\subsection{Segmentation and candidate generation}\label{sec:seg}

A binary object mask $M \in \{0,1\}^{H \times W}$ is obtained via
GroundingDINO \citep{groundingdino} + SAM \citep{sam}: GroundingDINO
localizes the object by text query and SAM refines the bounding box into a
pixel-accurate mask. When the target object is geometrically embedded in a
larger structure (e.g., a bolt head flush with a plate) and open-vocabulary
grounding fails to isolate it, SAM is run in class-agnostic proposal mode,
proposal indices are overlaid on the RGB image, and the VLM selects the
proposal covering the target.

The masked 3D point set is
$\mathcal{P}_M = \{\mathbf{p}(u,v) \mid M(u,v){=}1 \wedge
\mathrm{valid}(u,v)\}$, where $\mathrm{valid}$ requires finite coordinates
and positive in-range depth. We cluster masked pixel coordinates with
$k$-means ($k{=}8$) and compute 3D centroids of each cluster from valid-depth
pixels, producing the indexed candidate set $C$ of Section~\ref{sec:formal}.

Clustering runs once over the 2D pixel coordinates of the masked valid-depth
pixels from a fixed seed, and each candidate $\bar{\mathbf{p}}_j$ is the mean
of the back-projected 3D points of cluster $j$: \emph{cluster in 2D, average
in 3D}.

The independence of the candidate set from the VLM is conditional on the
mask, and the proposal fallback above is the one place the condition can
fail: there the VLM chooses the mask itself, and a wrong choice is a
perception failure no discrete answer can repair. In simulation, ground-truth
segmentation replaces GroundingDINO+SAM throughout
(Section~\ref{sec:benchdesign}), so every simulated result comes from the
mask-independent path.

\subsection{Axis-Lateral Keypoint (ALK) construction}\label{sec:alk}

We construct four keypoints
$\mathbf{c}_1,\mathbf{c}_2,\mathbf{c}_3,\mathbf{c}_4\in\mathbb{R}^3$ to anchor
the rigid retargeting.

\subsubsection{Axial endpoints ($\mathbf{c}_1, \mathbf{c}_2$)}
The two candidate IDs the VLM returns (Section~\ref{sec:vlm}) define the
principal task direction---the long axis of a cup, the shaft of a bolt. The
axis is \emph{semantically anchored}, not PCA-defined: the only geometric
requirement is a positive separation
$\|\mathbf{c}_1 - \mathbf{c}_2\| \ge \dax > 0$ (Section~\ref{sec:prop2}).

\subsubsection{Lateral centroids ($\mathbf{c}_3, \mathbf{c}_4$)}
The two selected candidates carry image-plane positions $(u_1,v_1)$ and
$(u_2,v_2)$; the line through them partitions the mask into two halfplane sets
$S_+$ and $S_-$ via the signed cross product (an unnormalized signed distance)
\begin{equation}
s(u,v) = (u - u_1)(v_2 - v_1) - (v - v_1)(u_2 - u_1),
\end{equation}
with $s(u,v) \ge 0$ assigned to $S_+$, and $\mathcal{P}_{S_\pm}\subset
\mathcal{P}_M$ for the back-projections of the pixels in $S_\pm$. The anchors
$(u_i,v_i)$ are the \emph{2D $k$-means cluster centers} of the two selected
candidates, not the pinhole projections of their 3D centroids (the two
coincide only at equal depth). The lateral keypoints are the 3D centroids of
each halfplane set:
\begin{equation}
\mathbf{c}_3 = \mathrm{mean}(\mathcal{P}_{S_+}),\quad
\mathbf{c}_4 = \mathrm{mean}(\mathcal{P}_{S_-}).
\label{eq:c3c4}
\end{equation}
A degenerate split---one side empty---is reported as a perception failure.

The two axial points carry the principal direction and endpoint semantics;
the two lateral points resolve the rotation about that axis. Three ordered,
non-collinear correspondences already fix an element of $SE(3)$, so under the
margin conditions of Section~\ref{sec:prop2} the quadruple determines
$\mathbf{T}$ up to the object's symmetry stabilizer, and the fourth point
buys conditioning---through the $\sigma_2 + \sigma_3$ that governs the
Procrustes perturbation scaling (Section~\ref{sec:adaptive})---rather than
identifiability. We keep it because pooled success is unchanged, with one
per-task cell running the other way (Section~\ref{sec:ablation}).

\subsection{VLM-based discrete disambiguation}\label{sec:vlm}

The discrete variables of \eqref{eq:phispace} are posed to the VLM as
classifications over indexed candidates, each constrained to structured
JSON. Restricting the VLM to classification over $|\Phi_i| \le k$ candidates
bounds the decision error to the candidate-set granularity, and a malformed
reply can be caught and re-queried.

Four of the five variables are asked; $\phi_3$ is not. The lateral swap bit
relates the target scene to the demonstration, and the deployed prompts show
the model a single target image, from which that relation cannot be judged;
the prompts therefore pin $\phi_3 = 0$, which is correct whenever the camera
does not mirror the view between the two captures, the case in every capture
reported here. The measured classification burden thus sits on
$\phi_1/\phi_2$ (and $\phi_4/\phi_5$ where a grasp is selected). The
consequence surfaces on the $C_2$-symmetric pouring vessel, whose axis order
a single image cannot fix: the induced map takes the $180^{\circ}$ flip on
about half the seeds (Section~\ref{sec:mokareal}). The verbatim prompts are
part of the evaluation record (Section~\ref{sec:realvlm}).

\subsection{Closed-form alignment and bounded registration}\label{sec:align}

With ordered ALK correspondences between demonstration and target, we solve
the orthogonal Procrustes problem \citep{kabsch1976} over the four point
pairs:
\begin{equation}
\min_{\mathbf{R}\in SO(3),\,\mathbf{t}}\sum_{j=1}^{4}
\|\mathbf{R}\mathbf{p}_j + \mathbf{t} - \mathbf{q}_j\|^2 .
\label{eq:kabsch}
\end{equation}
$\mathbf{R}$ is obtained from the SVD of the cross-covariance matrix;
$\mathbf{t}$ aligns the centroids. All four ALK points enter the sum in
simulation; the hardware pipeline used
$\{\mathbf{c}_1,\mathbf{c}_3,\mathbf{c}_4\}$ (Section~\ref{sec:ablation}).
Including $\mathbf{c}_2$ is a conditioning choice, not an identifiability one
(Section~\ref{sec:alk}). Starting from this initialization, we refine
$\Tmap$ via keypoint-anchored bounded registration, minimizing the
\emph{averaged} symmetric Chamfer distance, in the sense of chamfer matching
\citep{borgefors1988chamfer}:
\begin{equation}
\begin{split}
d_{\mathrm{ch}}(\mathcal{X},\mathcal{Y}) = \frac{1}{2}\bigg(
&\frac{1}{|\mathcal{X}|}\sum_{\mathbf{x}\in\mathcal{X}}
\min_{\mathbf{y}\in\mathcal{Y}}\|\mathbf{x}-\mathbf{y}\| \\
&{}+ \frac{1}{|\mathcal{Y}|}\sum_{\mathbf{y}\in\mathcal{Y}}
\min_{\mathbf{x}\in\mathcal{X}}\|\mathbf{y}-\mathbf{x}\|\bigg),
\end{split}
\label{eq:chamfer}
\end{equation}
within the bounded $SE(3)$ neighborhood $B$
($|\Delta\alpha_i| \le 15^\circ$, step $5^\circ$;
$|\Delta t_i| \le 20\,\mathrm{mm}$, step $10\,\mathrm{mm}$). Unlike standard
ICP, the initialization encodes semantic ALK correspondences rather than
nearest-neighbor associations, and the bounded search prevents drift to
spurious symmetry-equivalent alignments---at scale, the dominant ICP failure
mode (Section~\ref{sec:campaignA}).

The bounds and steps above define a grid, but the
solver does not enumerate its $42{,}875$-pose product. What runs is greedy coordinate
descent over the six perturbation parameters in a fixed order, sweeping one
parameter's grid values while the other five hold their incumbent values and
replacing the incumbent the moment a candidate lowers the objective
(first improvement), for two passes: an analytic cost of $61$ Chamfer
evaluations, measured median $63$. Each parameter stays inside its own bound
at every step, so the iterate never leaves
$B \cdot \mathbf{T}_{\mathrm{init}}(\phi)$; because $B$ is a per-axis box its
corner reaches a $24.7^{\circ}$ total rotation and a $34.6\,\mathrm{mm}$
translation, further than the ``$\pm 15^{\circ}/\pm 20$\,mm'' shorthand
suggests. Both clouds are subsampled to at most 2000 points from a fixed
shared seed, and \eqref{eq:chamfer} is evaluated on those dense subsamples,
not on the keypoints. The perturbation rotates about the centroid of the
$\mathbf{T}_{\mathrm{init}}$-mapped source subsample and then translates,
which keeps the rotation and translation coordinates from working against
each other in the sweep.

\subsection{Conditioning-adaptive bounded registration}\label{sec:adaptive}

The fixed bound $B$ embodies a trust assumption: the ALK initialization is
within $15^{\circ}$ of the semantically correct pose. A classical
perturbation result says when that assumption holds and which direction fails
first. For keypoint errors bounded by $\varepsilon$, the
rotation error of the orthogonal Procrustes solution scales as
$\varepsilon/(\sigma_2+\sigma_3)$ \citep{soderkvist1993}, where
$\sigma_1 \ge \sigma_2 \ge \sigma_3$ are the singular values of the centered
demonstration ALK configuration. The sensitivity is anisotropic: a rotation
about the singular direction $\mathbf{u}_i$ of that configuration is resisted
with stiffness $\sigma_j + \sigma_k$, $\{i,j,k\} = \{1,2,3\}$, so the largest
amplification belongs to the direction of \emph{greatest} spread---for the
ALK quadruple, the principal axis
$\mathbf{c}_1\mathbf{c}_2$, about which keypoint noise rotates a slender
object's solution almost freely. This is a scaling statement and not an error
bar---$\varepsilon$ and the constant of the first-order analysis are not
measured here---but the denominator is a function of the demonstration alone,
so it can be evaluated before any target is observed. A fixed $B$ with equal
bounds on all three rotation axes is mismatched to that anisotropy: it can be
violated along the principal axis while remaining slack everywhere else, and
enlarging every axis equally multiplies the search volume in the
well-conditioned directions, admitting further local minima of the non-convex
Chamfer objective. We therefore make
the registration bound a function of the measured conditioning: at runtime,
if the conditioning ratio $(\sigma_2+\sigma_3)/\sigma_1$ of the centered
demonstration ALK---the demonstration alone, no ground truth and no
target-scene information---falls below $\tau_\sigma = 0.40$, the rotation
bound about the ALK principal axis widens to $\pm 90^{\circ}$, all other axes
and the translation keeping the base bounds. The search proceeds
coarse-to-fine: $15^{\circ}$ coarse steps of rotation about the world-frame
image of the axis, scored on \eqref{eq:chamfer}, followed by the standard
bounded refinement of Section~\ref{sec:align} around the best coarse pose.

The threshold is calibrated once, as the rounded midpoint between the slender
pour object (conditioning ratio 0.359) and the nearest well-conditioned task
(0.434); Section~\ref{sec:adaptive-results} reports the measured values and
margins. This is \emph{same-task} calibration: $\tau_\sigma$ is fitted on the
five demonstration objects of the benchmark and evaluated on those same five,
with margins of 8--26\%, so a sixth object landing in the gap would require
re-deriving the threshold (Section~\ref{sec:discussion}). The
discrete--continuous decomposition is preserved: the VLM's discrete answers
still select the basin of \eqref{eq:mp}; the adaptive bound only enlarges the
basin along the single direction in which the initialization is
uninformative. The widening is not extended to $\pm 180^{\circ}$: a
$C_2$-symmetric body has Chamfer-identical poses at $\theta$ and
$\theta + 180^{\circ}$, a stabilizer-quotient degree of freedom that geometry
cannot decide (Section~\ref{sec:prop2}) and that belongs to the semantic
channel. The added cost is a median of $76$ Chamfer evaluations per call
against the base search's $63$. The volume argument says selective widening
is the cheaper option, not that uniform widening must fail: in simulation the
two match in success rate and differ only in cost and branch robustness
(Section~\ref{sec:adaptive-results}).

\emph{Scope of validation.} This stage postdates the real-robot study of
Section~\ref{sec:real} and is evaluated \emph{in simulation only}
(Section~\ref{sec:adaptive-results}); the real-robot results in this article
are those of the fixed-bound system, and no hardware experiment reported here
exercises the adaptive path. The bound does make a falsifiable hardware
prediction: the criterion should fire on the slender bolt and bottle-cap
demonstrations and improve the two tasks whose dominant real failure mode was
geometric alignment residual. Their conditioning ratios were never measured,
so the prediction stands untested.

\subsection{Coarse-to-fine grasp point selection}\label{sec:grasp}

For tasks requiring a task-specific grasp, we select a 3D grasp point in two
VLM-guided stages: coarse ($k_g{=}5$ regions, $\phi_4$) then fine ($k_g$
subregions, $\phi_5$), both $k$-means regions over the object pixels.

Write $\mathbf{g}^d$ for the demonstration grasp point and
$\tilde{\mathbf{g}}^t = \Tmap\,\mathbf{g}^d$ for its image under the
retargeting map. The target grasp point $\mathbf{g}^t$ is the point of the
$\phi_5$-selected fine region \emph{nearest} to $\tilde{\mathbf{g}}^t$, and
the translation correction
$\Delta\mathbf{g} = \mathbf{g}^t - \tilde{\mathbf{g}}^t$ is applied
uniformly to all retargeted waypoints; it consumes no ground truth, being a
projection of the pipeline's own mapped point onto the region its own
discrete answers selected.

\emph{Simulation and hardware differ in this one rule.} The hardware
pipeline takes $\mathbf{g}^t$ as the mean of the $10$ points of the selected
region closest to that region's own centroid; the ablation of
Section~\ref{sec:campaignA} switches the correction off altogether and does
not compare the two variants.

The correction cancels the translation term of the mapped contact point,
leaving only the lever-arm rotation term. The paired ablation of
Section~\ref{sec:campaignA} finds no evidence of benefit, so the correction
remains a component of the hardware pipeline and is excluded from the
recommended simulated configuration.

\subsection{Execution}\label{sec:compliance}

Each task is specified by a single kinesthetic demonstration: three
synchronized RGB-D keyframes with TCP poses---\emph{approach},
\emph{pre-grasp} (where ALK extraction is performed) and
\emph{post-action}---all three mapped by $\Tmap$.

Residual geometric and contact errors are absorbed during contact-critical
segments by admittance control \citep{hogan1985impedance}, used in its
admittance rather than impedance form because the manipulator accepts
velocity commands. The commanded twist is the sum of a tracking term
proportional to the position and orientation errors and the velocity
response of a mass--damper $\mathbf{M}\dot{\mathbf{v}} +
\mathbf{D}\mathbf{v} = \mathbf{F}_{\mathrm{ext}}$ driven by the wrist wrench,
with $\mathbf{M}$ and $\mathbf{D}$ diagonal and positive definite and no
stiffness term: nothing pulls the tool back towards the reference, and all
reference following is carried by the tracking term. The reference is
re-anchored per waypoint, so drift accumulated on one compliant segment does
not carry into the next. One parameter set, held constant across the five
real-robot tasks on a $125$\,Hz loop, is in the released code.

\section{Analysis: conditional decoupling and
identifiability}\label{sec:analysis}

The experimental program turns on two properties: how an error attributes
to one stage or the other, and when the ALK quadruple fixes a pose. Neither
is a theorem about the pipeline's performance; both are tested in
Sections~\ref{sec:sim}--\ref{sec:real}.

\subsection{Conditional decoupling and error attribution}\label{sec:prop1}

Semantic errors \emph{propagate}: a wrong discrete choice changes the
continuous output, so the two stages are not statistically independent and an
unqualified ``decoupling'' claim would be wrong. What holds is conditional
determinism plus error attribution. With $\phi^{*}$ the semantically correct
assignment and $\hat{\mathbf{T}} = \mathbf{T}^{*}(\hat{\phi})$ the executed
map, the end-to-end pose error splits by cases,
\begin{equation}
e(\hat{\mathbf{T}}) \;=\;
\begin{cases}
e_{\mathrm{geo}}(\phi^{*}), & \hat{\phi} = \phi^{*},\\[2pt]
e_{\mathrm{sem}}(\hat{\phi}, \phi^{*}), & \hat{\phi} \ne \phi^{*},
\end{cases}
\label{eq:attribution}
\end{equation}
a decomposition whose content is not the split---exactly one case
applies---but the asymmetry between the branches, which we claim are separated
in magnitude. On the upper one $e_{\mathrm{geo}}$
depends only on sensing noise and the registration residual, and is governed by
the conditioning of the ALK configuration (Section~\ref{sec:adaptive}) together
with the compactness of $B$: the continuous stage cannot move the solution
outside the bound, whatever the sensor does. On the lower one, write $\dsem$
for the minimum separation between the keypoint configurations induced by
$\hat{\phi}$ and $\phi^{*}$, measured modulo the object's symmetry group $G$
(Section~\ref{sec:prop2}). If $\dsem > 0$---the two assignments are not related
by a symmetry of the object---we expect $e_{\mathrm{sem}}$ to be bounded below
by a monotone function of $\dsem$, so that a wrong assignment cannot
masquerade as a well-aligned one. We assert that lower bound rather than prove
it, and only for $(\phi_1, \phi_2, \phi_3)$, since $\dsem$ is a function of
the ALK quadruple alone. The grasp-region variables $\phi_4, \phi_5$ leave the
quadruple bit-identical, so $\dsem \equiv 0$ and the bound is vacuous for
them, although their errors are real---they displace the contact point without
moving the retargeting map---and are among those injected in
Section~\ref{sec:injection}.

How large $\dsem$ is in practice is empirical rather than
constructive---$k$-means places no lower bound on inter-candidate spacing,
and the spacings we measure happen to be centimeter-scale---so attribution is
a prediction to be tested. Section~\ref{sec:injection} tests it by corrupting
$\phi$ at controlled rates and finds the two regimes separable by a single
rotation-error threshold wherever the stabilizer is trivial, the residual
overlap confined to the symmetric objects, where $\dsem$ can vanish.
Corrupting all five variables jointly, that experiment corroborates the bound
for $(\phi_1,\phi_2,\phi_3)$, which is what moves the map, but cannot isolate
$\phi_4$ or $\phi_5$, invisible to the separation statistic by construction.

Writing success as the mixture
\begin{equation}
P(s) = P(s \mid \hat{\phi}=\phi^{*})\, P(\hat{\phi}=\phi^{*})
+ P(s \mid \hat{\phi}\ne\phi^{*})\, P(\hat{\phi}\ne\phi^{*}),
\label{eq:mixture}
\end{equation}
two further consequences are testable, and Sections~\ref{sec:injection}
and~\ref{sec:realvlm} test both: (i) $P(s \mid \hat{\phi}=\phi^{*})$ is a
property of the geometry stack alone and hence independent of \emph{which}
VLM produced the assignment; (ii) clean and corrupted rollouts occupy
magnitude-separated error regimes wherever the stabilizer is trivial. A third
consequence is not on that list: linear degradation of success in an
independent corruption rate $\rho$ is the law of total probability and holds
of \emph{any} two-stage system, so measuring it tests the injection harness
rather than the architecture (Section~\ref{sec:injection}).

\subsection{Identifiability and the symmetry stabilizer}\label{sec:prop2}

Two margin conditions on the ALK quadruple suffice to fix a pose in the
noise-free case: (i) the axial margin $\|\mathbf{c}_1 - \mathbf{c}_2\| \ge
\dax > 0$, and (ii) the off-axis margin $\mathrm{dist}(\mathbf{c}_j,
\mathrm{line}(\mathbf{c}_1,\mathbf{c}_2)) \ge \dlat > 0$ for $j \in \{3,4\}$.
They make the quadruple non-collinear with quantitative margins, and three
ordered non-collinear correspondences determine an element of $SE(3)$
uniquely (the reflection that would make the solution ambiguous is not in
$SE(3)$); the fourth point adds conditioning, not identifiability
(Section~\ref{sec:adaptive}).

Symmetry is a separate matter, and it limits any geometric keypoint scheme
rather than ours in particular. Let $G = \{\,g \in SE(3) : g \cdot \mathcal{P}
= \mathcal{P}\,\}$ be the object's symmetry group. If $g \in G$ then
$\mathcal{P}$, its candidate set, and hence the ALK quadruple are unchanged,
so $\mathbf{T}$ and $\mathbf{T}g$ induce identical keypoints: any keypoint
scheme that is a deterministic function of geometry determines pose only up to
$G$. For a cylinder $G \supseteq SO(2)$ about the axis, so the azimuth is
unidentifiable \emph{from geometry} however large the margins are---and
equally unresolvable by the discrete channel, since no finite set of indexed
answers can name a point of a continuous orbit. The swap bit supplies exactly
the discrete part of this quotient: exchanging the two lateral half-planes
maps the quadruple to the one obtained by rotating $180^{\circ}$ about the
axis, so $\phi_3$ (with the order of $\phi_1,\phi_2$) selects between two
poses related by that half-turn---the choice a $C_2$ body leaves geometrically
undecidable, and no more: on a body with a continuous stabilizer the same bit
picks two members of a one-parameter family and leaves the azimuth free
whatever it answers. Hence rotation error on such objects is reported modulo
$G$, and the adaptive stage of Section~\ref{sec:adaptive} searches the
continuous direction geometrically instead of asking about it. Both halves
show up in our experiments: the can's azimuth is never recovered and is not
expected to be (Section~\ref{sec:symmetry}), while the $C_2$ pouring vessel's
branch \emph{is} a well-posed question the deployed single-image protocol
does not put to the model (Sections~\ref{sec:vlm} and~\ref{sec:mokareal}).

Margins and stabilizer are distinct quantities: $(\dax, \dlat)$ measure how
well-conditioned a quadruple is, $G$ how much of the pose is
\emph{unlabelable} from geometry at any conditioning. Symmetry does not drive
the margins to zero ($\dlat = 1.13\,\mathrm{cm}$ for the can, the smallest of
six objects but far from degenerate). A sphere, or an object with no
semantically distinguished axis, falls outside the construction's premise as
a matter of the stabilizer, not of measurement noise. Both margins are
lengths in the ALK configuration, computed at runtime from the masked RGB-D
point cloud---depth is what makes them metric; a 2D mask alone cannot---so
the system can check whether (i) and (ii) hold before executing.
Section~\ref{sec:symmetry} reports the measured margins across six objects
and shows that a margin-magnitude check, $\dlat \gtrsim 1.5$\,cm, separates
them along their true symmetry classes.

\section{Simulation benchmark}\label{sec:sim}

\subsection{Benchmark design}\label{sec:benchdesign}

\begin{figure}
  \centering
  \includegraphics[width=\textwidth]{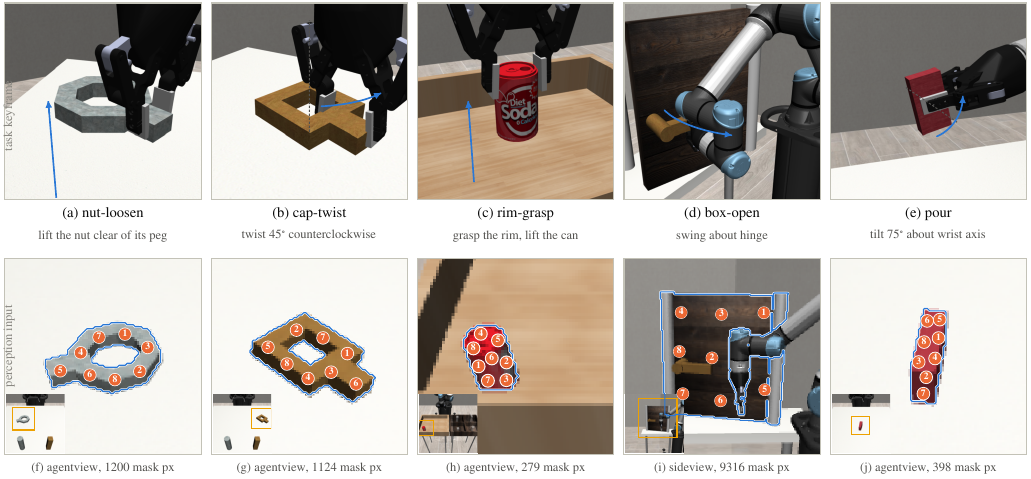}
  \caption{The five simulation benchmark tasks (robosuite~1.4.1/MuJoCo).
  Top row, (a)--(e): close-up of the keyframe where the scripted expert is
  engaged, with the required motion drawn as a straight arrow (translation)
  or an arc about a dashed axis (rotation); in (d) the arc is drawn past the
  executed $20^{\circ}$ swing for legibility, and in (e) the pour vessel is
  an elongated box, not a liquid-carrying container. Bottom row, (f)--(j):
  what perception consumes for the same task (target seed 1000)---the
  $256\times256$ RGB-D render of the perception camera, cropped and zoomed
  as for the VLM query (inset: full frame with the crop window), with the
  ground-truth instance mask outlined in blue, the $k=8$ candidate centers
  numbered as in the markup image, and the mask pixel counts
  (Section~\ref{sec:noise}).}
  \label{fig:simtasks}
\end{figure}

We built a five-task benchmark in robosuite~1.4.1/MuJoCo
\citep{zhu2020robosuite, todorov2012mujoco} (Fig.~\ref{fig:simtasks}), its
tasks analogues of the five contact-rich hardware tasks of
Section~\ref{sec:real}: \emph{nut-loosen} (lift a round nut off its peg;
mirrors bolt loosening without the unthreading rotation, which cap-twist
exercises instead), \emph{cap-twist} (in-place $45^{\circ}$
counterclockwise---loosening-direction---twist of a square nut; mirrors
bottle-cap twisting), \emph{rim-grasp} (grasp a cylindrical can by its upper
rim and lift it clear), \emph{box-open} (rotate a cabinet door open;
mirrors carton opening), and \emph{pour} (grasp an elongated vessel and tilt
$75^{\circ}$). The pour vessel is a custom elongated box with an identifiable
long axis; a near-cubic variant is deliberately retained as an
\emph{out-of-scope} probe for the margin conditions of
Section~\ref{sec:prop2} (Section~\ref{sec:symmetry}). Ground-truth instance
segmentation replaces GroundingDINO+SAM; RGB-D renders feed the same
perception code as the real system.

\emph{Relation to the hardware tasks.} The simulated tasks are
geometry-matched analogues, not reproductions: they preserve the
object-centric geometry the retargeting map must recover and the ambiguity
that makes the discrete questions non-trivial, but not the contact dynamics
or the admittance controller (the simulated executor is robosuite's
operational-space controller). The two setups are therefore compared only on
method ordering and failure mechanism (Section~\ref{sec:realsim}).

\emph{Success criteria.} Table~\ref{tbl:criteria} states the five success
predicates, each evaluated on the simulator's ground-truth object state,
measured relative to the object's settled initial pose, once after the full
rollout (pour's orientation condition is checked over the whole trajectory,
since the apex of the pour occurs mid-rollout). Two properties matter for
the results below: pour's criterion is orientation-aware, so a $180^{\circ}$
body flip of the vessel fails it even when the lift succeeds, and box-open's
threshold ($17.2^{\circ}$) lies within $3^{\circ}$ of the swing the
demonstration achieves ($\approx 20^{\circ}$), the strictest criterion in the
suite. Full definitions ship with the released task code.

\begin{table}
\caption{Success criteria of the five simulation tasks. All displacements are
relative to the object's settled initial pose and are evaluated after the full
rollout, except pour's orientation condition, which is evaluated over the whole
trajectory. Lengths in cm, angles in degrees.}
\label{tbl:criteria}
\centering\footnotesize
\begin{tabular}{@{}l p{0.50\textwidth} p{0.25\textwidth}@{}}
\toprule
Task & Success criterion & Orientation checked? \\
\midrule
nut-loosen & Round nut lifted $\Delta z \ge 5$\,cm above its settled initial
height; no $xy$ constraint. &
\textbf{No}---position only. \\
\addlinespace
cap-twist & Square nut turned \emph{in place}: $|\Delta\psi| \ge 30^{\circ}$
about the world $z$ axis, \emph{and} center within $3$\,cm of the initial
$xy$. &
Yaw only, world frame, and \textbf{sign-blind}: $-45^{\circ}$ and
$+45^{\circ}$ score identically. \\
\addlinespace
rim-grasp & Can lifted $\Delta z \ge 5$\,cm \emph{and} grasped at evaluation:
both finger pads in contact with the can (contact test only). &
\textbf{No}---position plus grasp. \\
\addlinespace
box-open & Cabinet hinge joint coordinate $> 0.3$\,rad
$\approx 17.2^{\circ}$ (the simulator's native door criterion). A joint
angle; no position term. &
Not applicable---a joint coordinate, not a pose. \\
\addlinespace
pour & (i)~Vessel lifted $4$\,cm above the table at the end of the rollout;
(ii)~at some step while lifted, the vessel's body $z$ axis lies
within a $45^{\circ}$ half-angle cone of the demonstrated pour direction,
both in the vessel's settled initial frame---evaluated over the trajectory,
since the apex of the pour is mid-rollout. &
\textbf{Yes}---full 3-D axis-to-axis angle, in the object's frame. \\
\bottomrule
\end{tabular}
\end{table}

\emph{Placement distributions.} Every target scene draws the object's
position and yaw from a fixed per-task distribution (the \emph{medium}
difficulty tier; the exact windows ship with the released task definitions).
Each distribution was verified feasible before the experiments by a scripted
expert driven by the ground-truth object transform, which succeeds on all
five tasks.

\emph{Protocol.} Every method runs on identical (task, seed) target
scenes---60 paired seeds per task at the medium tier, 5 tasks and 11
methods, 3{,}300 rollouts for the main campaign and about 26{,}000 across
all campaigns and ablations; ``paired'' means any two methods are compared
on exactly the same scenes. Unless stated otherwise, the discrete choices
are made by an \emph{oracle}---the ground-truth answer to each discrete
question, read from the simulator state---so that an oracle-driven arm
measures the ceiling attributable to everything except the model.
Section~\ref{sec:realvlm} measures the
real-VLM discrete error separately, which composes with the
oracle-conditioned success by \eqref{eq:mixture}. Success comparisons
versus the full system use exact McNemar tests \citep{mcnemar1947}, which
compare two arms on their \emph{discordant} seed pairs (scenes where
exactly one of the two succeeds), with Holm correction \citep{holm1979}
within each family; proportions carry Wilson 95\% intervals
\citep{wilson1927}.

\emph{Methods.} \texttt{ours\_full} (ALK + Procrustes + bounded registration
+ grasp correction); ablations \texttt{ours\_noreg} and
\texttt{ours\_nocorr}; geometry baselines \texttt{icp} and
\texttt{icp\_centroid}; \texttt{moka\_oracle} (a MOKA-style mark-based anchor
with \emph{perfect} pixel marking---its best case; a mark supplies a contact
\emph{position} but no orientation, so its map is translation-only,
$\mathbf{R} = \mathbf{I}$); \texttt{gt\_corr\_procrustes} (Procrustes on four
sampled keypoints with \emph{ground-truth correspondences}; not an
implementation of ReKep \citep{rekep}, whose deployable counterpart is
Section~\ref{sec:rekepreal}); and
keypoint-form ablations \texttt{kp\_fps4}, \texttt{kp\_random4},
\texttt{kp\_pca2}, \texttt{kp\_dense\_init}, all running the identical
Procrustes-plus-registration stack (Section~\ref{sec:ablation}). All
baselines execute through the same waypoint path and gripper schedule; no
baseline receives our grasp-point correction.

\emph{Oracle-correspondence baselines are upper bounds, not systems.}
\texttt{gt\_corr\_procrustes}, \texttt{kp\_fps4} and \texttt{kp\_random4} are
supplied with oracle keypoint correspondences---the quantity our discrete
stage exists to obtain---and see no VLM, tracker or detector noise, so every
number reported for them below is an \emph{upper bound} on a real
implementation of the same idea. We do not outperform them in
simulation; pooled, two of them rank above us. The deployable comparisons are
Sections~\ref{sec:mokareal}--\ref{sec:generality}, on two model families.

\subsection{Main comparison}\label{sec:campaignA}

\begin{figure}
  \centering
  \includegraphics[width=\linewidth]{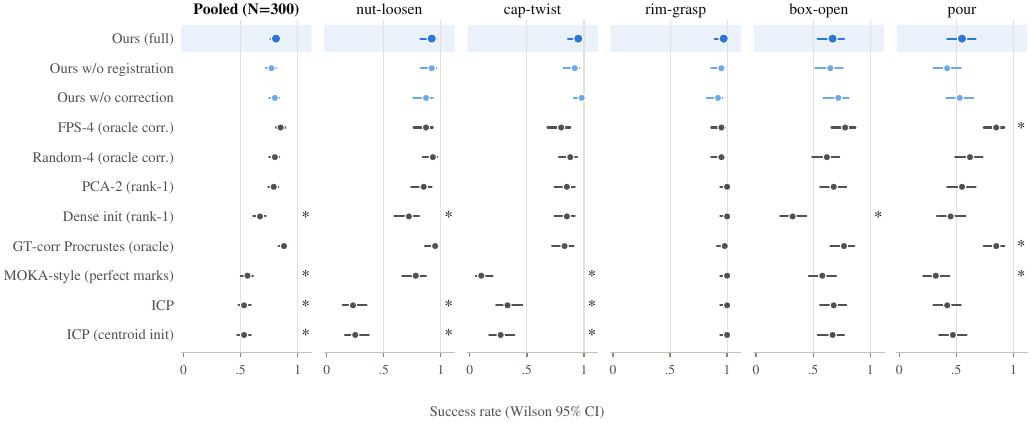}
  \caption{Table~\ref{tbl:campaignA} in graphical form (Campaign A): success
  rate with Wilson 95\% intervals, per task and pooled. An asterisk marks a
  method separated from Ours (full) by a Holm-corrected exact McNemar test;
  the ``oracle corr.'' and ``perfect marks'' rows are upper bounds
  (Section~\ref{sec:benchdesign}); ``rank-1'' labels a degenerate keypoint
  configuration.}
  \label{fig:campaignA}
\end{figure}

Table~\ref{tbl:campaignA} and Fig.~\ref{fig:campaignA} report pooled and
per-task success with paired McNemar tests.
Pooled over 5 tasks $\times$ 60 seeds ($N=300$ per method), the full system
reaches $243/300 = 0.81$ $[0.76, 0.85]$; Holm-corrected at $0.05$,
\texttt{icp} ($0.53$), \texttt{icp\_centroid} ($0.53$), \texttt{moka\_oracle}
($0.56$) and \texttt{kp\_dense\_init} ($0.67$, whose keypoint configuration
is rank-deficient; Section~\ref{sec:ablation}) are significantly worse
($p < 10^{-4}$). Per task, on the nut tasks ICP converges to wrong
symmetry branches (success 14--20/60 at $p<10^{-4}$). On pour the comparison
inverts: \texttt{ours\_full} reaches $33/60$ while two of the three
oracle-correspondence baselines (\texttt{kp\_fps4} and
\texttt{gt\_corr\_procrustes}) reach $51/60$
($p_{\mathrm{holm}} = 4\times10^{-4}$ each); on this thin object the ALK
cluster-centroid correspondences are the weak link, and closing that gap is
what the conditioning-adaptive stage of Section~\ref{sec:adaptive-results}
does. The dense and ICP-family methods fail pour differently: the vessel
admits a $180^{\circ}$ body flip, and \texttt{icp}, \texttt{icp\_centroid},
\texttt{moka\_oracle} and \texttt{kp\_dense\_init} land on it on 29--33 of 60
seeds, which the orientation-aware criterion scores as the orientation
failure it is; the ALK map commits to the semantically anchored branch
(Section~\ref{sec:symmetry}). Finally, the translation-only
\texttt{moka\_oracle} collapses on cap-twist (6/60) because a mark supplies
position but not orientation, so its map cannot survive a yaw change even
with perfect pixel marks---the flaw is structural
($\mathbf{R} = \mathbf{I}$), not pixel noise. The symmetry-branch failure is
the same one the hardware study observes qualitatively
(Section~\ref{sec:real}).

\begin{table}
\caption{Main comparison (Campaign A), pooled over the 5 tasks ($N=300$ per
method), exact McNemar vs.\ \texttt{ours\_full}, Holm-corrected within each
family. \texttt{gt\_corr\_procrustes}, \texttt{kp\_fps4} and
\texttt{kp\_random4} receive oracle correspondences and \texttt{moka\_oracle}
perfect pixel marks: upper bounds, not deployable systems.
Fig.~\ref{fig:campaignA} shows the per-task breakdown; the full per-task
listing is in the evaluation record (see Data availability).}
\label{tbl:campaignA}
\centering\footnotesize
\setlength{\tabcolsep}{4pt}
\begin{tabular*}{\tblwidth}{@{\extracolsep{\fill}}llcccc@{}}
\toprule
Task & Method & $k/n$ [Wilson 95\% CI] & test & $p$ vs ours\_full & $p$ (Holm) \\
\midrule
ALL & ours\_full & $243/300 = 0.81$ [0.76, 0.85] & -- & -- & -- \\
 & icp & $160/300 = 0.53$ [0.48, 0.59] & mcnemar & <1e-4 & <1e-4 \\
 & icp\_centroid & $159/300 = 0.53$ [0.47, 0.59] & mcnemar & <1e-4 & <1e-4 \\
 & kp\_dense\_init & $200/300 = 0.67$ [0.61, 0.72] & mcnemar & <1e-4 & <1e-4 \\
 & kp\_fps4 & $255/300 = 0.85$ [0.81, 0.89] & mcnemar & 0.1818 & 0.7272 \\
 & kp\_pca2 & $236/300 = 0.79$ [0.74, 0.83] & mcnemar & 0.4350 & 1.0000 \\
 & kp\_random4 & $240/300 = 0.80$ [0.75, 0.84] & mcnemar & 0.7982 & 1.0000 \\
 & moka\_oracle & $167/300 = 0.56$ [0.50, 0.61] & mcnemar & <1e-4 & <1e-4 \\
 & ours\_nocorr & $241/300 = 0.80$ [0.75, 0.84] & mcnemar & 0.8238 & 1.0000 \\
 & ours\_noreg & $231/300 = 0.77$ [0.72, 0.81] & mcnemar & 0.0501 & 0.2505 \\
 & gt\_corr\_procrustes & $263/300 = 0.88$ [0.83, 0.91] & mcnemar & 0.0135 & 0.0809 \\
\bottomrule
\end{tabular*}

\end{table}

The pooled ranking places us third: \texttt{gt\_corr\_procrustes} pools at
$0.877$ and \texttt{kp\_fps4} at $0.850$ against our $0.810$, and both
consume oracle correspondences (Section~\ref{sec:benchdesign}). The
\texttt{gt\_corr\_procrustes} lead is the closest any baseline comes to a
significant win (raw $p = 0.0135$, Holm $0.081$), and $18$ of its net $20$
successes come from pour---the task the conditioning-adaptive stage of
Section~\ref{sec:adaptive-results} repairs. On box-open ($40/60$ for
\texttt{ours\_full}) no well-conditioned method separates from
\texttt{ours\_full} (all Holm $p = 1.0$); the only method clearly separated
there is the rank-1 \texttt{kp\_dense\_init} ($19/60$, Holm $0.0032$).

\emph{Component ablations.} Registration: pooled 243 vs.\ 231
(\texttt{ours\_full} vs.\ \texttt{ours\_noreg}), McNemar $p = 0.0501$ raw,
$p_{\mathrm{holm}} = 0.25$---not separable on a clean sensor---with the
direction favoring registration on four of five tasks, no task favoring the
ablation, and mean rotation error on the three trivial-stabilizer tasks
improving from $6.3^{\circ}$ to $3.3^{\circ}$. The clean-sensor benchmark is
not where this component works; Section~\ref{sec:noise} resolves the ablation
under sensor noise. Grasp correction: 243 vs.\ 241, discordant $11/9$,
$p = 0.82$, no task separating, the sign inconsistent across tasks, and the
ablation \emph{ahead} on box-open, the task where the correction moves the
waypoints most. There is no evidence in this benchmark that the grasp-point
correction helps, though the $11/9$ discordant pairs cannot exclude a small
effect in either direction: the claim is ``no evidence of benefit'', not
``no effect''.

\subsection{Conditioning-adaptive registration}\label{sec:adaptive-results}

\begin{figure}
  \centering
  \includegraphics{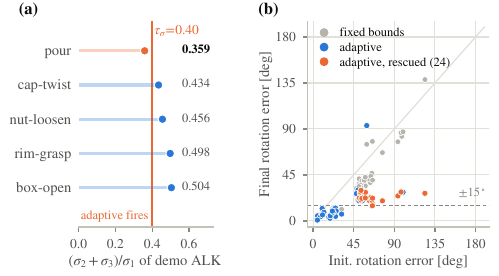}
  \caption{Conditioning-adaptive bounded registration. (a) The runtime
  trigger quantity per task: pour alone falls below the calibrated threshold
  $\tau_\sigma = 0.40$, so the adaptive path fires on pour only. (b)
  Initialization versus final rotation error on the 60 paired pour seeds;
  grey = fixed bounds, blue = adaptive, orange = the seeds the widened axis
  search turns from failure into success. Initializations beyond
  $\pm15^{\circ}$ (dashed) cannot be repaired under fixed bounds by
  construction.}
  \label{fig:adaptive}
\end{figure}

Table~\ref{tbl:adaptive} and Fig.~\ref{fig:adaptive} evaluate
Section~\ref{sec:adaptive} on the same paired seeds. The runtime conditioning
check is per-task deterministic: pour is the only task below threshold
(ratio 0.359 vs.\ 0.434--0.504 elsewhere), so the adaptive stage triggers on
60/60 pour seeds and 0/240 seeds of the four well-conditioned tasks, where
every rollout is bit-identical to the non-adaptive baseline; the trigger
margin there is 8--26\%.

\begin{table}
\caption{Conditioning-adaptive registration on the worst-conditioned
in-scope task (pour, 60 paired seeds), with no-regression checks on the four
well-conditioned tasks; exact McNemar vs.\ the fixed-bound baseline. The
recommended configuration is selective widening alone; the depth prior is
shown separately because it costs six seeds.}
\label{tbl:adaptive}
\scriptsize
\setlength{\tabcolsep}{1.8pt}
\begin{tabular*}{\tblwidth}{@{\extracolsep{\fill}}lccc@{}}
\toprule
Method (pour) & Success & Rot.\ med.\ & McNemar \\
\midrule
ours\_full, fixed bounds & 33/60 = 0.55 & $32.0^{\circ}$ & --- \\
ours\_full \textbf{+ adaptive} & \textbf{57/60 = 0.95} & $20.0^{\circ}$ &
\begin{tabular}[t]{@{}l@{}}$+24/{-}0$,\\$p{=}1.2{\times}10^{-7}$\end{tabular} \\
\quad\emph{with depth prior} & 51/60 = 0.85 & $19.0^{\circ}$ &
\begin{tabular}[t]{@{}l@{}}$+19/{-}1$,\\$p{=}4.0{\times}10^{-5}$\end{tabular} \\
kp\_fps4 (oracle corr.) & 51/60 = 0.85 & $20.2^{\circ}$ &
\begin{tabular}[t]{@{}l@{}}$0/6$ vs.\ adaptive,\\$p{=}0.031$\end{tabular} \\
\midrule
\multicolumn{4}{@{}l@{}}{\emph{No-regression checks (60 seeds each;}} \\
\multicolumn{4}{@{}l@{}}{\emph{trigger rate 0/60; ratio vs.\ $\tau_\sigma{=}0.40$):}} \\
nut\_loosen + adaptive & 55/60 & ratio 0.456 & $+0/-0$ (bit-identical) \\
cap\_twist + adaptive & 57/60 & ratio 0.434 & $+0/-0$ (bit-identical) \\
rim\_grasp + adaptive & 58/60 & ratio 0.498 & $+0/-0$ (bit-identical) \\
box\_open + adaptive & 40/60 & ratio 0.504 & $+0/-0$ (bit-identical) \\
\bottomrule
\end{tabular*}
\end{table}

Success on pour rises from $33/60$ to $57/60$ ($+24/{-}0$ discordant seeds,
$p = 1.2\times10^{-7}$). Those $24$ seeds are the diagnosed failure mode:
their initialization rotation errors (median $57.9^{\circ}$) were unreachable
under the fixed $\pm 15^{\circ}$ bound by construction and are pulled to a
median of $22.7^{\circ}$ by the widened axis search. ALK plus adaptive
registration reaches $57/60$ against \texttt{kp\_fps4}'s $51/60$, a baseline
consuming the ground-truth correspondences our method replaces with discrete
VLM answers ($0/6$ discordance in our favor, raw $p = 0.031$, which does not
survive Holm correction). No adaptive rollout takes the $180^{\circ}$ flip
(0/60; the one pour rollout above $90^{\circ}$ is a $93^{\circ}$ residual,
not a flip), so the improvement comes from rotation estimation rather than
symmetry exploitation, and the three remaining failures are all
mapping-stage, none flip-adjacent. The threshold margin is modest: with five
demonstration objects $\tau_{\sigma}$ is calibrated on the objects it is
evaluated on, not learned (same-task calibration;
Section~\ref{sec:adaptive}).

\emph{Uniform versus selective widening.} In the hardware study
(Section~\ref{sec:real}), enlarging the registration bounds uniformly brought
no improvement. We reproduced that sweep in simulation, taking the bound
uniformly from the published $\pm15^{\circ}/\pm20\,\mathrm{mm}$ out to
$\pm90^{\circ}/\pm60\,\mathrm{mm}$ (the full grid is in the evaluation
record): on the four well-conditioned tasks widening changes pooled success
by exactly zero ($210/240$ at every plain uniform setting, $p = 1.00$ after
Holm), while on the one ill-conditioned task---outside $\pm15^{\circ}$ on
$83\%$ of seeds---it raises success from $33/60$ to $51$--$56/60$
($p \le 2\times10^{-4}$). The reconciling variable is conditioning, not bound
size, and no object in the hardware study had a configuration in that regime.
Uniform widening does not, however, fail where selective widening succeeds
($55/60$ against $57/60$, $p = 0.50$); what separates them is cost and
branch robustness. Selective widening spends a median of $76$
Chamfer evaluations per call against uniform's $291$ and leaves the rate of
symmetry-branch solutions ($>90^{\circ}$ rotation error) at the fixed-bound
baseline's $5/300$ (on pour, the only task where it fires, $1/60$ under both;
elsewhere the rollouts are identical), where uniform $\pm90^{\circ}$
quadruples it to $20/300$ ($p_{\mathrm{Holm}} = 0.003$) and a coarse-to-fine
uniform variant sextuples it to $30/300$ ($p_{\mathrm{Holm}} = 8\times10^{-6}$)---wrong-branch
solutions the success column cannot see, since they land on the round nut
and the can, whose criteria are invariant to that branch. One caveat: the pouring vessel's
slender axis lies nearly along a world axis, which favors the uniform
coordinate-descent parameterization, so the success equivalence should not be
generalized to objects whose slender axis sits between coordinate axes; the
cost and branch-rate differences do not depend on that alignment.

\emph{The depth prior.} The adaptive path has a second component. It replaces
the two lateral ALK heights by their mean when the demonstration cloud's
lateral extent ratio falls below
$\tau_{\mathrm{lat}} = 0.65$ (calibrated, like $\tau_\sigma$, as a same-task
midpoint). Isolated, it \emph{hurts} on the one task where it
fires---$57/60$ without it against $51/60$ with it ($p = 0.031$, not
surviving Holm)---and never fires on the other four tasks ($0/240$), so the
recommended configuration is conditioning-adaptive widening \emph{without}
the depth prior.

Everything above drives the registration stage from oracle discrete answers.
On the deployable grid of Section~\ref{sec:mokareal}, with only the
registration
step changed, the recommended configuration completes $206/300$ against
\texttt{ours\_vlm}'s $205/300$ ($p = 1$) and never turned a success into a
failure on any of the 300 paired scenes. The conditioning gate reads the
demonstration-side ALK (one cached query per task), so the trigger is
per-task constant and noisy target-scene answers cannot flip it: it fired on
$60/60$ pour rollouts and $0/240$ elsewhere, exactly as under oracle answers.
The scope of that claim is narrow---safe under VLM noise (150 against 149 on
the 232 rollouts whose target-scene answer disagrees with the oracle), and it
rescued the one wrong-branch initialization inside the $\pm 90^{\circ}$
window---but the dominant real-VLM failure is a ${\sim}180^{\circ}$
endpoint-pair flip, outside that window by construction: the adaptive stage
repairs in-window initialization error and is not a VLM-error-correction
mechanism.

Everything in this subsection is simulated (Section~\ref{sec:adaptive}).

\subsection{Keypoint construction: which points, and how
many}\label{sec:ablation}

\emph{Which construction.} We ablate the four-point ALK construction against
simpler alternatives (Table~\ref{tbl:ablation}), all running the
\emph{identical} Procrustes-plus-bounded-registration stack; the ALK row is
\texttt{ours\_nocorr}.

\begin{table}
\caption{Keypoint-form ablation (pooled over 5 tasks, $N=300$; identical
solver stack). $\sr = \sigma_2 + \sigma_3$ of the centered demonstration
configuration. FPS-4 and Random-4 receive \emph{oracle} ground-truth-NN
correspondences; ALK correspondences come from the discrete channel.}
\label{tbl:ablation}
\scriptsize
\setlength{\tabcolsep}{2.0pt}
\begin{tabular*}{\tblwidth}{@{\extracolsep{\fill}}lccc@{}}
\toprule
Construction & Success & Rot.\ err mean/med [$^\circ$] & $\sr$ mean \\
\midrule
kp\_fps4 (oracle corr.)    & 0.850 & 12.9 / 4.3 & 0.110 \\
kp\_random4 (oracle corr.) & 0.800 & 17.5 / 5.0 & 0.071 \\
ALK (ours\_nocorr)         & 0.803 & 17.3 / 4.7 & 0.063 \\
kp\_dense\_init            & 0.667 & 59.0 / 9.4 & 0 (rank-1) \\
kp\_pca2                   & 0.787 & 32.4 / 5.5 & 0 (rank-1) \\
\bottomrule
\end{tabular*}
\end{table}

\begin{figure}
  \centering
  \includegraphics{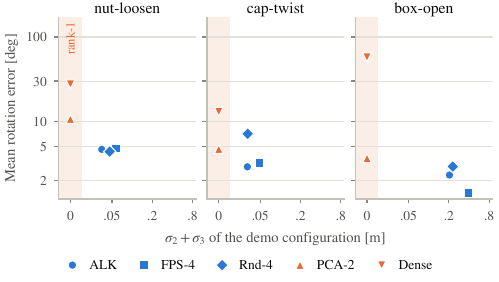}
  \caption{The Procrustes conditioning scaling at work: mean rotation error
  versus $\sr = \sigma_2 + \sigma_3$ of the centered demonstration
  configuration for the five constructions of Table~\ref{tbl:ablation}, on
  the three trivial-stabilizer tasks (raw rotation error is stabilizer-free
  there). Log-log; the shaded band holds the two rank-deficient constructions
  ($\sr = 0$).}
  \label{fig:ablation}
\end{figure}

The rotation-error column (Fig.~\ref{fig:ablation}) separates along the line
the $\varepsilon/(\sigma_2+\sigma_3)$ scaling predicts: the two
rank-deficient constructions have $\sr = 0$ and much larger rotation error
(means 32--59$^{\circ}$ vs.\ 13--18$^{\circ}$). In success,
\texttt{kp\_dense\_init} is pooled-significantly worse ($0.667$,
$p_{\mathrm{holm}} < 10^{-4}$) while \texttt{kp\_pca2} is not ($0.787$): the
axis-only construction survives wherever the success functional does not read
the roll it cannot estimate. The scaling is a claim about \emph{rotation
identifiability}, which success tracks only where the task functional reads
the rotation (Table~\ref{tbl:criteria}).
Among well-conditioned constructions, ALK is statistically indistinguishable
from FPS-4 and Random-4 (medians $4.3$--$5.0^{\circ}$), but both
competitors were given oracle correspondences that no real system supplies.
\emph{ALK's advantage is not the four-point geometry; it is the
correspondence channel}: bounded discrete VLM classifications rather than an
unavailable oracle or a continuous prediction (Section~\ref{sec:realvlm}).

\emph{How many points.}
The hardware study of Section~\ref{sec:real} entered three of the four points
into \eqref{eq:kabsch}, $\{\mathbf{c}_1, \mathbf{c}_3, \mathbf{c}_4\}$,
omitting the second axial endpoint. We evaluate four subsets on the same
5 tasks $\times$ 60 paired seeds (Table~\ref{tab:alk-subset-success}).

\begin{table}
\centering
\caption{End-to-end success of the closed-form alignment point subsets (medium tier, 60 paired seeds per task, oracle discrete answers, bounded registration and grasp correction on). $p$: exact McNemar vs the four-point default, paired by seed.}
\label{tab:alk-subset-success}
\scriptsize
\setlength{\tabcolsep}{4pt}
\begin{tabular*}{\tblwidth}{@{\extracolsep{\fill}}lccccc@{}}
\toprule
task & alk4 & alk3\_c134 & alk3\_c123 & alk2\_c12 & $p$ (4-pt vs 3-pt) \\
\midrule
nut\_loosen & 0.92 & 0.92 & 0.92 & 0.77 & 1 \\
cap\_twist & 0.95 & 0.92 & 0.93 & 0.92 & 0.727 \\
rim\_grasp & 0.97 & 0.98 & 1.00 & 1.00 & 1 \\
box\_open & 0.67 & 0.53 & 0.52 & 0.68 & 0.0768 \\
pour & 0.55 & 0.68 & 0.87 & 0.55 & 0.00781 \\
\midrule
pooled & \textbf{0.81} & \textbf{0.81} & \textbf{0.85} & \textbf{0.78} & 1 \\
\bottomrule
\end{tabular*}
\end{table}

Dropping $\mathbf{c}_2$ lowers $\sigma_2 + \sigma_3$ on all five tasks,
makes the configuration exactly coplanar, and worsens the closed-form
rotation measurably ($+0.70^{\circ}$ median, $p = 7.8\times10^{-7}$); yet
end-to-end the two are statistically indistinguishable ($243$ against $242$
of $300$, $p = 1.0$), because the shared bounded refinement recovers most of
the closed-form gap---a result about the registration stage rather than the
keypoints. The axial-only variant is likewise not separable in pooled success
($235/300$, $p = 0.35$) while carrying the worst estimates of the four: the
same lesson as the rank-1 constructions above. One per-task difference is
significant and runs \emph{against} the four-point set: on the slender
pouring vessel, whose lateral centroids are the depth-noise-dominated
keypoints, the three-point sum reaches $41/60$ versus $33/60$ (Holm
$p = 0.039$) and dropping a lateral point instead reaches $52/60$; the
conditioning-adaptive stage reaches $57/60$ from the four-point construction
(Section~\ref{sec:adaptive-results}). We keep all four
points---equal pooled success, strictly better conditioning, no
recalibration---with one caveat: dropping $\mathbf{c}_2$ raises the
\emph{normalized} conditioning ratio, so no raw three-point configuration in
this benchmark falls below $\tau_{\sigma} = 0.40$ (the smallest is $0.489$),
and the threshold of
Section~\ref{sec:adaptive} must be re-derived if the point set changes.

\subsection{Sensitivity and validity checks}\label{sec:noise}\label{sec:resolution}

\begin{figure}
  \centering
  \includegraphics[width=\linewidth]{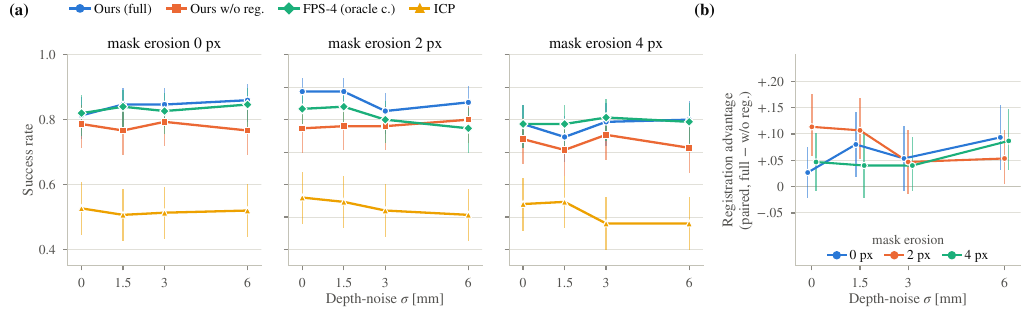}
  \caption{Sensor-noise sensitivity (Campaign B). (a) Success versus depth
  noise, faceted by mask erosion, with Wilson 95\% intervals. (b) The
  registration contribution as a paired quantity: mean per-unit difference
  (Ours full $-$ Ours w/o registration) with 95\% cluster-bootstrap
  intervals. Depth noise is inert; the whole effect is erosion.}
  \label{fig:noise}
\end{figure}

\emph{Sensor noise.} Section~\ref{sec:campaignA} left the registration
ablation unresolved on a clean sensor ($p = 0.0501$ raw), so we degrade the
sensor: four methods (ours, the Procrustes-only ablation, Mask+ICP, and the
oracle-correspondence FPS-4 variant) run over Gaussian depth noise
$\sigma_d \in \{0, 1.5, 3, 6\}$\,mm crossed with mask erosion
$e \in \{0, 2, 4\}$\,px on $30$ paired seeds ($7{,}200$ rollouts), with one
noise realization shared by all methods and pooled comparisons made by
cluster bootstrap over the $150$ paired (task, seed) units
(Table~\ref{tbl:noisegrid}, Fig.~\ref{fig:noise}).

\begin{table}
\centering
\caption{Success rate vs sensor noise (depth $\sigma_d$ mm crossed with mask
erosion $e$ px), pooled over 5 tasks $\times$ 30 paired seeds ($n=150$ per
cell). The trailing column and the trailing row of each method block are the
marginals, each pooled over the other axis.}
\label{tbl:noisegrid}
\footnotesize
\setlength{\tabcolsep}{4pt}
\begin{tabular}{@{}llccccc@{}}
\toprule
 & $e$ & \multicolumn{4}{c}{depth $\sigma_d$ (mm)} & all \\
\cmidrule(lr){3-6}
method & (px) & 0 & 1.5 & 3 & 6 & $\sigma_d$ \\
\midrule
ours\_full  & 0 & 0.81 & 0.85 & 0.85 & 0.86 & 0.84 \\
            & 2 & 0.89 & 0.89 & 0.83 & 0.85 & 0.86 \\
            & 4 & 0.79 & 0.75 & 0.79 & 0.80 & 0.78 \\
            & all $e$ & 0.83 & 0.83 & 0.82 & 0.84 & \\
\midrule
ours\_noreg & 0 & 0.79 & 0.77 & 0.79 & 0.77 & 0.78 \\
            & 2 & 0.77 & 0.78 & 0.78 & 0.80 & 0.78 \\
            & 4 & 0.74 & 0.71 & 0.75 & 0.71 & 0.73 \\
            & all $e$ & 0.77 & 0.75 & 0.78 & 0.76 & \\
\midrule
icp         & 0 & 0.53 & 0.51 & 0.51 & 0.52 & 0.52 \\
            & 2 & 0.56 & 0.55 & 0.52 & 0.51 & 0.53 \\
            & 4 & 0.54 & 0.55 & 0.48 & 0.48 & 0.51 \\
            & all $e$ & 0.54 & 0.53 & 0.50 & 0.50 & \\
\midrule
kp\_fps4    & 0 & 0.82 & 0.84 & 0.83 & 0.85 & 0.83 \\
            & 2 & 0.83 & 0.84 & 0.80 & 0.77 & 0.81 \\
            & 4 & 0.79 & 0.79 & 0.81 & 0.79 & 0.79 \\
            & all $e$ & 0.81 & 0.82 & 0.81 & 0.80 & \\
\bottomrule
\end{tabular}
\end{table}

The registration contribution is resolved: pooled over the eleven perturbed
cells, our full system reaches $0.830$ against the ablation's $0.761$, a
paired advantage of $+6.9$ points (bootstrap CI $[+4.7, +9.2]$,
$p < 10^{-4}$), favoring registration in all twelve cells
and larger in the perturbed cells than in the
clean one ($+0.027$, $p = 0.42$). The mechanism holds across the grid: our
median rotation error stays within $4.5$--$6.3^{\circ}$ while the ablation
runs $8.9$--$13.1^{\circ}$. Our symmetry-branch failures ($>90^{\circ}$) stay
at initialization-level rates and match the ablation's, since such errors
enter with the initialization and bounded refinement never crosses a branch;
Mask+ICP's branch failure rate is structural and noise-invariant at
$0.41$--$0.43$.

Depth noise itself is inert: $\sigma_d$ up to $6$\,mm leaves every method
within $0.04$ of its clean-depth value, the largest drift being Mask+ICP's
$0.54 \to 0.50$, because zero-mean per-pixel noise averages out of both the
$k$-means centroids and the Chamfer objective and never moves the mask. The
entire effect is mask erosion, so this is a segmentation robustness result
rather than a depth accuracy one---and erosion hurts the ALK correspondence
channel first: on the thin pouring vessel, whose mask loses $72\%$ of its
pixels at $4$\,px, we fall from $0.56$ to $0.31$ while the
oracle-correspondence FPS-4 baseline, which shares our entire geometric
stack, falls only from $0.77$ to $0.74$. Cluster centroids on an eroded mask
move; oracle correspondences do not, which points at mask-robust
correspondence acquisition as the next design target.

\emph{Render resolution.} Every evaluation above renders at $256\times256$,
which leaves the smaller objects covered by few pixels (median target mask
$249$ pixels for rim-grasp). We re-ran a matched subset at $384$ and $512$
pixels---two render sizes $\times$ four tasks $\times$ 30 paired seeds
$\times$ five methods, $1{,}200$ rollouts, plus the adaptive pour
arm---changing nothing but the camera resolution. The results are not
resolution-limited: pooled success moves by at most nine points and no pooled
comparison against the $256$-pixel run survives Holm correction; the two
low-pixel tasks do \emph{not} improve with four times the pixels; and
quadrupling the mask area leaves the back-projected centroid error flat
($17.8 \to 18.3\,\mathrm{mm}$), identifying the residual as single-view
surface-centroid bias rather than pixel discretization. Orderings, which is
what a paired comparison claims, are stable: nine of ten pooled method pairs
keep their sign at all three resolutions, the one reversal is between the two
methods this benchmark never claims to separate, and every ordering the
article does claim keeps its sign. Two results strengthen with resolution:
the conditioning-adaptive pour advantage ($+0.30 \to +0.43$) and the
registration contribution ($+0.04 \to +0.12$). The gap to the
oracle-correspondence baseline on pour does not close with more pixels---a
conditioning property of the slender configuration, not a sampling artifact.
One exception: dense Mask+ICP is resolution-\emph{unstable} on the door
($21 \to 16 \to 30$ of 30), the largest mask in the suite.

\subsection{Controlled VLM error injection: testing conditional
decoupling}\label{sec:injection}

Section~\ref{sec:prop1} predicts that clean and corrupted rollouts occupy
magnitude-separated error regimes. With probability
$\rho \in \{0, 0.1, 0.2, 0.5, 1.0\}$ per rollout, the target-side
discrete choice is corrupted after the oracle solves it, while the
demonstration side stays oracle (a real VLM error manifests as a wrong target
correspondence against a fixed, once-verified demonstration annotation); the
corruption rules ship with the released code. Five tasks $\times$ 40 paired
seeds per rate, 800 new rollouts; every non-injected rollout at $\rho > 0$
reproduced its reference run bit-exactly.

\begin{figure}
  \centering
  \includegraphics[width=\linewidth]{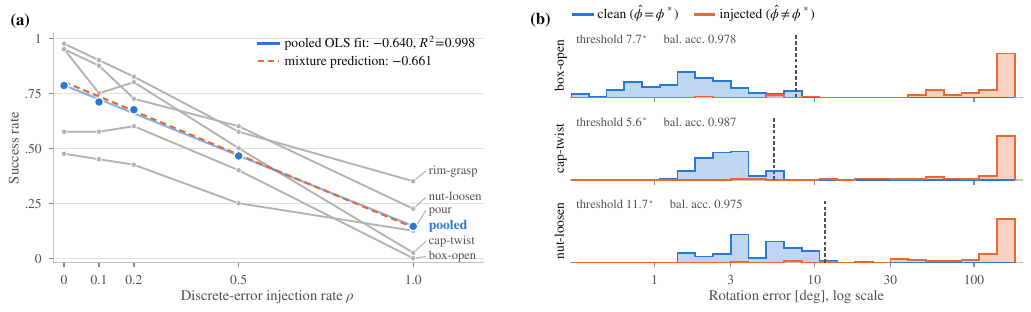}
  \caption{VLM error injection (Campaign C). (a) Success versus the
  injection rate $\rho$: pooled OLS fit against the mixture-model prediction
  \eqref{eq:mixture} (dashed). (b) Rotation-error histograms of clean versus
  injected rollouts on the three trivial-stabilizer tasks; dashed $=$ the
  best separating threshold. The two lines in (a) coincide; the regimes in
  (b) barely overlap.}
  \label{fig:injection}
\end{figure}

\emph{Regime separation} (Fig.~\ref{fig:injection}). On the three trivial-stabilizer tasks the regimes are essentially
disjoint---clean rotation error has single-digit 90th percentiles
($\le 8.4^{\circ}$), injected medians are 163--177$^{\circ}$ with 10th
percentiles of 35--54$^{\circ}$, and a single threshold separates clean from
injected with balanced accuracy 0.975--0.987.
Pooled $P(s \mid \mathrm{injected}) = 52/371 = 0.14$, and the
survivors concentrate in or near the object's stabilizer, as
Section~\ref{sec:prop2} predicts; on box-open, with no symmetry and no slack,
$P(s \mid \mathrm{injected}) = 0/69$: a wrong basin is never rescued.
Uniformly random errors are a \emph{lower} bound on wrong-answer survival:
real VLM errors are often near-misses (Section~\ref{sec:realvlm}).
\emph{Consistency check (linearity).} Pooled success falls from
0.79 to 0.14 as $\rho \to 1$ with $R^2 = 0.9984$, fitted slope $-0.640$
against the mixture-model prediction $-0.661$. The agreement establishes that
the harness corrupts at the rate it claims and that the conditional success
rates are $\rho$-independent; it is not evidence about the architecture, for
the reason given in Section~\ref{sec:prop1}.

\subsection{Comparison with deployed baselines}\label{sec:realvlm}

Oracle discrete answers isolate the geometry; this subsection deploys the
pipeline with a real, open VLM---Qwen3-VL-32B-Instruct
\citep{bai2025qwen3vl}; serving configuration in the released code---and
compares it, on the same scenes, seeds, executor and success criteria,
against the two published VLM interfaces discussed in
Section~\ref{sec:related}: mark-based selection (MOKA) and relational
constraint authoring (ReKep). We first measure the model's discrete answer
accuracy and its end-to-end cost relative to the oracle (four tasks
$\times$ 30 target scenes on the Campaign-A seeds; $\phi_1/\phi_2$ are
VLM-answered and $\phi_3$ is pinned by the prompt (Section~\ref{sec:vlm}),
the grasp-region variables stay oracle, so the matched oracle reference is
\texttt{ours\_nocorr}), then report the two head-to-heads at 60 paired seeds
per task.

\paragraph{Protocol} Four rules govern every VLM-driven arm in the
simulation study. (i)~One fixed prompt per task, frozen before the first
evaluation query and never tuned per scene or per model; the second model
family of Section~\ref{sec:generality} consumed the same prompts verbatim.
(ii)~The one change made during prompt iteration, a marker-legibility fix, is
applied identically to all arms, ours and the baselines'. (iii)~ReKep's authored
constraint programs run in a sandbox, and a program that fails to run is
retried once before being scored as an authoring failure---a retry that
favors that baseline. (iv)~The demonstration-side answers are queried once
per task and verified by a human offline, which we consider part of the
one-shot contract. The verbatim prompts, markup renderers, segmentation
configuration and stored query records for both model families are part of
the evaluation record (see Data availability).

\begin{table}
\caption{Real-VLM discrete classification accuracy (Qwen3-VL-32B, $N=30$
scenes/task). Raw agreement is misleading because the oracle's endpoint
\emph{order} convention is arbitrary; the symmetry-corrected column scores
the induced transform.}
\label{tbl:vlmclass}
\centering\footnotesize
\begin{tabular}{lcccccc}
\toprule
task & $\phi_1$ & $\phi_2$ & pair-set & $\phi_3$ & joint & sym.-corr. \\
\midrule
nut\_loosen & 1/30 & 1/30 & 11/30 & 30/30 & 1/30 & \textbf{26/30} \\
cap\_twist & 22/30 & 12/30 & 11/30 & 30/30 & 11/30 & \textbf{17/30} \\
rim\_grasp & 10/30 & 10/30 & 3/30 & 16/30 & 2/30 & \textbf{8/30} \\
box\_open & 19/30 & 17/30 & 15/30 & 30/30 & 15/30 & \textbf{15/30} \\
\midrule
pooled &  &  &  &  &  & \textbf{66/120} \\
\bottomrule
\end{tabular}

\end{table}

\begin{table}
\caption{End-to-end success with the real VLM (\texttt{ours\_vlm})
against the matched oracle reference, and the coordinate-interface ablation
\texttt{coord\_vlm} (the same model asked for pixel coordinates instead of
an index; Section~\ref{sec:realvlm}) against the position-only
\texttt{moka\_oracle}; anchor err is \texttt{coord\_vlm}'s median 3-D
anchor error.}
\label{tbl:vlme2e}
\centering\footnotesize
\begin{tabular}{lcccccc}
\toprule
task & ours\_vlm & ours (oracle $\phi$) & $p$ & coord\_vlm & moka\_oracle (perfect marks) & anchor err [mm] \\
\midrule
nut\_loosen & 27/30 & 28/30 & 1 & 0/30 & 25/30 & 143 \\
cap\_twist & 24/30 & 29/30 & 0.125 & 1/30 & 4/30 & 125 \\
rim\_grasp & 28/30 & 29/30 & 1 & 4/30 & 30/30 & 155 \\
box\_open & 16/30 & 22/30 & 0.070 & 0/30 & 11/30 & 2833 \\
\midrule
pooled & 95/120 & 108/120 &  & 5/120 & 70/120 &  \\
\bottomrule
\end{tabular}

\end{table}

\paragraph{Classification accuracy} (Table~\ref{tbl:vlmclass}). All
classification queries parsed successfully. Raw index agreement is a
misleading metric---on nut-loosen the VLM consistently uses the opposite
endpoint order from the oracle's arbitrary sign convention (raw 1/30) while
being symmetry-correct in 26/30 scenes---so we report symmetry-corrected
accuracy: the induced ALK transform matches the oracle's up to the object's
stabilizer. These accuracies are properties of this model as much as of the
interface, and Section~\ref{sec:generality} finds them substantially lower on
a second VLM family. Pooled, $66/120 = 0.55$, ranging from 0.87 (nut-loosen)
to 0.27 (rim-grasp, where ``disagreement with the oracle'' is mostly a
symmetry-equivalent azimuth choice on the $SO(2)$-symmetric can: scored
against ground truth rather than against the oracle's own noisy transform,
the model's choice is equivalent modulo the symmetry group in 19/30 scenes).

\paragraph{End-to-end cost of the real model} (Table~\ref{tbl:vlme2e}). Replacing the oracle with the
real VLM is close to free on two of the four tasks---one rollout in thirty on
nut-loosen and rim-grasp---and costs on the other two: $16.7$ points on
cap-twist ($24/30$ vs.\ $29/30$, $p = 0.125$, not significant at $n = 30$ but
not small either) and $20$ points on box-open ($16/30$ vs.\ $22/30$,
$p = 0.070$). Pooled, $95/120 = 0.79$ against the oracle reference
$108/120 = 0.90$. On box-open, wrong-corner picks among the door candidates
under robot-arm occlusion propagate into the map; 10 of the 14 failures are
mapping-stage.

\begin{figure}
  \centering
  \includegraphics[width=\linewidth]{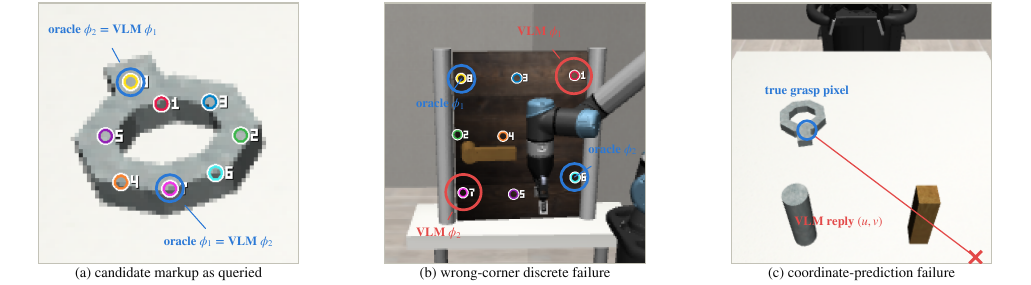}
  \caption{The two interfaces, as the real VLM saw them (Qwen3-VL-32B).
  (a) Candidate markup, nut-loosen: the model returns the oracle's endpoint
  pair in the opposite order, a sign convention the symmetry-corrected metric
  forgives. (b) The discrete failure mode, box-open: under arm occlusion the
  model picks door candidates one corner off. (c) The pixel-regression
  failure: the returned $(u,v)$ lands 208\,px from the true grasp pixel under
  the original pixel-coordinate prompt; the arm reported above uses the
  model's native grid and still misses by a 31\,px median.}
  \label{fig:vlmmarkup}
\end{figure}

\paragraph{Index selection versus coordinate regression}
(Fig.~\ref{fig:vlmmarkup}). Holding the model, the scenes, the seeds and the
downstream execution fixed, \texttt{coord\_vlm} asks the same model for the
target pixel $(u,v)$ corresponding to a marked demonstration grasp point,
lifted to a 3D anchor. It probes the coordinate-prediction interface rather
than MOKA, whose VLM \emph{selects} among candidate marks drawn on the image
(Section~\ref{sec:mokareal}). The arm is reported in its strongest variant (coordinates on the
model's native grid, a bounds check, and a demonstration image for
context), and every reply parses, at a median error of 31\,px.
\texttt{coord\_vlm} still completes only $5/120$ rollouts against
$95/120$ for the index interface on the same scenes ($b=90$, $c=0$,
$p = 1.6\times10^{-27}$). Two measurements say why: every
\texttt{coord\_vlm} success has pixel error $\le 14$\,px against that
31\,px median, and even a perfectly landed anchor is insufficient without a
rotation estimate---\texttt{moka\_oracle}, the same template with perfect
marks, scores $70/120$ here because its map has $\mathbf{R} = \mathbf{I}$,
a property of position-only anchoring rather than of any model.

\paragraph{The decoupling estimate, with a real VLM} Over the
\texttt{ours\_vlm} rollouts, $P(s \mid \mathrm{correct}) = 60/66 = 0.91$
vs.\ $P(s \mid \mathrm{wrong}) = 35/54 = 0.65$. Conditioned on a correct
discrete answer, the real-VLM pipeline matches the oracle reference
(box-open: $11/15 = 0.73$ vs.\ oracle $22/30 = 0.73$): the geometric stages
do not depend on \emph{who} answered the discrete questions, the conditional
success Section~\ref{sec:prop1} predicts. $P(s \mid \mathrm{wrong})$ is
inflated by the symmetric can, where most ``wrong'' answers are
stabilizer-equivalent azimuth choices; excluding rim-grasp it drops to
$15/32 = 0.47$.

\subsubsection{Head-to-head with the mark-based baseline}\label{sec:mokareal}
We reimplemented mark-based MOKA to its published design \citep{moka} as
\texttt{moka\_real}---contour marks plus the mask centroid, separate
high-level and mark-selection queries, its waypoint grid, antipodal grasp
proposals, and the grasp$\to$function axis as its orientation representation,
a genuine rotation channel that the translation-only \texttt{moka\_oracle}
lacks; no registration, as in MOKA---and ran it head-to-head against
our pipeline with the \emph{same} local Qwen3-VL-32B model, on the same
scenes, seeds, executor and success checkers. Fifteen adaptations were needed
to bridge simulator and paper and are documented with the released code, each
labeled with which system it favors; most favor MOKA, and the largest is an
\emph{oracle handle sub-mask on box-open}: MOKA's marks are placed on a
handle-restricted mask, the sub-object its own high-level query names, while
our pipeline must localize the handle inside the whole door assembly. All
prompts and the motion mapping were frozen on non-evaluation data.

\begin{table}
\caption{Head-to-head with the mark-based MOKA baseline driven by the same VLM
(Qwen3-VL-32B, 60 paired seeds per task); the second VLM family is
Table~\ref{tbl:campaignM}.}
\label{tbl:campaignJ}
\centering\scriptsize
\setlength{\tabcolsep}{3pt}
\begin{tabular}{@{}lcccccccc@{}}
\toprule
task & ours\_vlm & moka\_real & moka\_real\_strict & moka\_real\_wp & moka\_real\_ourcands & moka\_marks\_oracle & ours\_full & moka\_oracle \\
\midrule
nut\_loosen & 50/60 & 34/60 & 38/60 & 26/60 & 32/60 & 48/60 & 55/60 & 47/60 \\
cap\_twist & 48/60 & 4/60 & 9/60 & 5/60 & 11/60 & 32/60 & 57/60 & 6/60 \\
rim\_grasp & 58/60 & 58/60 & 55/60 & 53/60 & 48/60 & 41/60 & 58/60 & 60/60 \\
pour & 17/60 & 30/60 & 30/60 & 27/60 & 21/60 & 44/60 & 33/60 & 19/60 \\
box\_open & 32/60 & 10/60 & 10/60 & 6/60 & 22/60 & 52/60 & 40/60 & 35/60 \\
\midrule
pooled & \textbf{205/300} & \textbf{136/300} & \textbf{142/300} & \textbf{117/300} & \textbf{134/300} & \textbf{217/300} & 243/300 & 167/300 \\
\bottomrule
\end{tabular}
\par\smallskip
\parbox{\textwidth}{\footnotesize\emph{Arms:} \texttt{moka\_real} implements
MOKA's published interface; \texttt{moka\_real\_strict} uses MOKA-verbatim
anchor snapping and \texttt{moka\_real\_wp} its tile channel;
\texttt{moka\_real\_ourcands} runs MOKA's interface on \emph{our} $k$-means
marks; \texttt{moka\_marks\_oracle} is MOKA's pipeline with the mark chosen
perfectly. On box-open MOKA receives an oracle handle sub-mask, an advantage
our pipeline does not get, and the \texttt{moka\_marks\_oracle} box-open cell
must be read with that concession.}
\end{table}

Table~\ref{tbl:campaignJ} reports the result. Pooled over the five tasks,
\texttt{ours\_vlm} completes $205/300 = 0.68$ against \texttt{moka\_real}'s
$136/300 = 0.45$ (paired exact McNemar $107/38$, $p = 8.6\times10^{-9}$).
The 23-point advantage is a result about this model and should be read
throughout as ``with Qwen3-VL-32B'';
Section~\ref{sec:generality} re-runs both arms on an unrelated VLM family
with every prompt and scene frozen. The advantage is not explained by MOKA's
configuration choices (MOKA-verbatim anchor snapping pools at $0.47$, its
tile channel at $0.39$). Nor is it uniform: one task is a loss. We win where in-plane orientation must be recovered from a thin
feature (cap-twist $48/60$ vs.\ $4/60$; nut-loosen $50/60$ vs.\ $34/60$), we
win box-open ($32/60$ vs.\ $10/60$) despite \texttt{moka\_real}'s oracle
sub-mask concession there, rim-grasp is a tie ($58/60$ each: a vertical lift
of a rotationally symmetric can needs only the anchor), and
\texttt{moka\_real} beats us outright on pour ($30/60$ vs.\ our
$17/60$, Holm $p = 0.022$). The pour loss is scored under the same orientation-aware criterion as
every arm: our frozen pour prompt
cannot fix the \emph{order} of the two axial endpoints of a
two-fold-symmetric block from a single image, so the induced transform takes
the $180^{\circ}$ flip about half the time, while \texttt{moka\_real}'s
near-constant pour answer happens to be the centroid mark, whose anchor
transfers well.

Two diagnostics locate the mechanism. First,
\emph{\texttt{moka\_real}'s mark-selection channel carries almost no
information with this model}: its modal answer is a fixed index on most
tasks, and its mark-choice accuracy is at or below the best \emph{constant}
answer on four of the five tasks ($62/300$ pooled), while the same model,
asked our endpoint-pair question on the same images, is above chance and
above the best constant pair on all five. The orientation channel is where
that costs the most, and the mechanism is not the absence of a channel:
\texttt{moka\_real} does estimate a rotation, from the grasp$\to$function
axis, but the median absolute yaw error of that axis (folded into
$\pm 90^{\circ}$, since a parallel-jaw grasp is $\pi$-symmetric) is
$45$--$162^{\circ}$ across the five tasks---no better than uninformative on
every one---against our $3.7^{\circ}$ to $5.7^{\circ}$ on the three
well-conditioned tasks. A channel that exists but is answered at chance is
empirically indistinguishable from no channel at all. The interface class is
identical---bounded selection over annotated candidates, MOKA's contribution,
not ours---so the difference is \emph{which question} is posed: ``which single
mark is the grasp point?'' is answered no better than a positional prior,
while ``which two marks are the axial endpoints?'' is answered above chance
\emph{on this model}, and two indices support a closed-form 6-DoF map where a
point anchor supports none. Only the first half replicates on the second VLM
family (Section~\ref{sec:generality}); with two families neither half is a
claim about VLMs in general.

Second, \emph{MOKA's weak link is the selection, not the candidate pool}:
replaying MOKA's interface on \emph{our} $k$-means marks
(\texttt{moka\_real\_ourcands}) leaves pooled success unchanged at
$134/300 = 0.45$ ($p = 0.92$), with sign-flipping per-task effects (box-open
$+12$, Holm $p = 0.068$, where the contour marks sit far from the handle;
rim-grasp $-10$, Holm $p = 0.032$, where the contour \emph{is} the graspable
feature), and mark selection dominates the failures with either pool.
The oracle references bound what better selection could buy:
\texttt{moka\_marks\_oracle}, MOKA's pipeline with \emph{both} keypoints
chosen perfectly---so its orientation channel is oracle-fed too---pools at
$217/300 = 0.72$ against \texttt{ours\_full}'s $243/300 = 0.81$. What remains
at that ceiling is the mark-quantization floor (the best available mark sits
11--28\,mm from the demonstrated grasp point) and the fact that a two-mark
axis fixes a direction and not a frame, leaving the roll about it
undetermined; both are properties of the representation rather than of any
model. It beats \texttt{ours\_full} in two cells: box-open ($52/60$ against
$40/60$), where the oracle handle sub-mask adaptation is at work rather than
the representation, and pour ($44/60$ against $33/60$), the ill-conditioned
task the adaptive stage of Section~\ref{sec:adaptive-results} repairs. Query cost does not separate the systems: both issue one
VLM query per rollout, \texttt{moka\_real} plus two cached per-task queries.

\subsubsection{Head-to-head with the constraint-authoring baseline}\label{sec:rekepreal}
The other published interface is relational-constraint authoring, represented
by ReKep \citep{rekep}. The
oracle-correspondence row of Section~\ref{sec:campaignA} is not evidence
about it---that is why it is labeled \texttt{gt\_corr\_procrustes}---so we
implemented ReKep's actual interface as \texttt{rekep\_real} and ran it on
the same five tasks, seeds, executor, success criteria and Qwen3-VL-32B model that drive
\texttt{ours\_vlm} and \texttt{moka\_real}.
Keypoints are proposed by ReKep's own algorithm (DINOv2 patch features,
$k$-means, back-projection); the VLM authors a grasp keypoint plus constraint
functions over the demonstration and target keypoints; the solver is ReKep's
own \texttt{dual\_annealing}+SLSQP pair; there is no registration and no ALK,
as in ReKep. Adaptations are documented with the released code and labeled by
which system they favor; most favor ReKep, including MOKA's oracle handle
sub-mask on box-open and the sandboxed retry above. All prompts and
configuration were frozen on non-evaluation data.

\begin{table}
\caption{The relational-constraint (ReKep) baseline driven by the same VLM
(Qwen3-VL-32B, 60 paired seeds per task). All ReKep arms are single-shot---one
solve, one open-loop replay---as the paired design requires.}
\label{tbl:campaignL}
\centering\scriptsize
\setlength{\tabcolsep}{2.5pt}
\begin{tabular}{@{}lccccccccc@{}}
\toprule
task & rekep\_real & \begin{tabular}{@{}c@{}}rekep\_real\\\_ourcands\end{tabular} & \begin{tabular}{@{}c@{}}rekep\_oracle\\\_constraints\end{tabular} & \begin{tabular}{@{}c@{}}rekep\_oracle\_\\constraints\_ourcands\end{tabular} & ours\_vlm & moka\_real & ours\_full & moka\_oracle & \begin{tabular}{@{}c@{}}gt\_corr\\\_procrustes\end{tabular} \\
\midrule
nut\_loosen & 18/60 & 14/60 & 57/60 & 59/60 & 50/60 & 34/60 & 55/60 & 47/60 & 57/60 \\
cap\_twist & 4/60 & 2/60 & 46/60 & 54/60 & 48/60 & 4/60 & 57/60 & 6/60 & 50/60 \\
rim\_grasp & 25/60 & 36/60 & 51/60 & 60/60 & 58/60 & 58/60 & 58/60 & 60/60 & 59/60 \\
pour & 10/60 & 7/60 & 34/60 & 27/60 & 17/60 & 30/60 & 33/60 & 19/60 & 51/60 \\
box\_open & 12/60 & 3/60 & 20/60 & 45/60 & 32/60 & 10/60 & 40/60 & 35/60 & 46/60 \\
\midrule
pooled & \textbf{69/300} & \textbf{62/300} & \textbf{208/300} & \textbf{245/300} & \textbf{205/300} & \textbf{136/300} & 243/300 & 167/300 & 263/300 \\
\bottomrule
\end{tabular}
\par\smallskip
\parbox{\textwidth}{\footnotesize\emph{Arms:} \texttt{rekep\_real} is
ReKep's own pipeline on the frozen proposal density;
\texttt{rekep\_real\_ourcands} replaces its keypoint pool with our $k$-means
candidates; \texttt{rekep\_oracle\_constraints} authors the same constraint
structure from ground truth and runs the same solver---the ceiling of the
representation, not a deployable system. \texttt{ours\_vlm} and
\texttt{moka\_real} are the same-seed rollouts of Table~\ref{tbl:campaignJ};
the last three columns are the oracle references of
Table~\ref{tbl:campaignA}.}
\end{table}

Table~\ref{tbl:campaignL} reports the result. \texttt{rekep\_real} completes
$69/300 = 0.23$ $[0.19, 0.28]$ against \texttt{ours\_vlm}'s $205/300$ (paired
exact McNemar $150/14$, $p = 6.2\times10^{-30}$), and it also loses to
\texttt{moka\_real}'s $136/300$, making it the weakest deployable arm in the
study. Three qualifications apply. The comparison is \emph{single-shot}: ReKep re-solves at control rate with a keypoint tracker,
and the paired protocol here executes one retargeted trajectory per rollout,
which is what makes every method comparable. ReKep's published proposal density leaves a median of
\emph{two} keypoints per scene at our image scale---a configuration that
cannot express a 3-D rotation---so a denser setting was swept on
non-evaluation scenes and frozen in ReKep's favor (median 4--6 keypoints).
And path
constraints and collision terms are not implemented, because the shared
executor imposes identical kinematics on every method and leaves them nothing
to express.

\emph{The gap is the authoring channel, not the formulation.} The generated
code ran: $598$ of $600$
authoring queries produced runnable, sandbox-safe programs, and of
\texttt{rekep\_real}'s 231 failures, none are unrunnable code or
solver failures. Instead $169$ ($73\%$) are programs whose constraints
\emph{exclude} the ground-truth pose (median violation $17$--$62$\,mm at the
ground-truth transform, against a declared $10$\,mm tolerance) and a further
$48$ ($21\%$) admit it without pinning it down; the remaining $14$ are grasp
and execution failures. Hand the same constraint
structure and solver ground-truth correspondences and
\texttt{rekep\_oracle\_constraints} reaches $208/300 = 0.69$, statistically
indistinguishable from our real-VLM pipeline ($p = 0.84$); on our denser
$8$-keypoint pool the same ceiling reaches $245/300 = 0.82$, which
exceeds \texttt{ours\_vlm} and matches the oracle \texttt{ours\_full}.
Relational keypoint constraints are a good representation for this problem;
what a VLM cannot do is populate them. It cannot establish
cross-scene correspondence: only $19$--$59\%$ of the asserted
demonstration$\to$target pairs are geometrically correct, the characteristic
error being that index $i$ in one image means index $i$ in the other---an
assumption the prompt explicitly warns against. The signature is a median
translation error of $18$--$36$\,mm on four of the five tasks against a
median rotation error of $88$--$141^{\circ}$: the anchor transfers, the
relation does not. Closed-loop re-solving would not repair a wrongly authored
relation---it would converge to the same wrong sub-goal---so the $73\%$
bucket would largely survive the single-shot concession.

\emph{Where ReKep's ceiling beats us.} \texttt{rekep\_oracle\_constraints}
wins pour outright ($34/60$ vs.\ our $17/60$, Holm $p = 0.005$), for the same
reason MOKA does: our frozen pour prompt cannot fix the order of a
two-fold-symmetric block's endpoints. And on our candidate pool its ceiling
beats us pooled: with perfect correspondences an explicit
constraint-optimization formulation is at least as expressive as our
closed-form ALK transform, so our advantage is that our discrete question is
answerable, not that our geometry is richer. Query cost does not separate
them (one query per rollout each); ReKep's extra cost is compute, a median
$8$--$27$\,s global solve against milliseconds for a closed-form fit.
\texttt{gt\_corr\_procrustes} at $0.88$ and ReKep-structured constraints with
oracle correspondences at $0.82$ are both upper bounds given perfect
correspondences, while a deployable ReKep scores $0.23$: the gap \emph{is}
the correspondence problem.

\subsection{Generality across model families}\label{sec:generality}

Every deployable number above rests on one model, so the finding could be a
property of Qwen3-VL rather than of the questions posed. We therefore re-ran all three deployable arms
(\texttt{ours\_vlm}, \texttt{moka\_real}, \texttt{rekep\_real}) at full
$N = 300$ each on a second model, with the frozen prompts, scenes, seeds,
executor and success checkers of
Section~\ref{sec:realvlm} consumed verbatim---no
prompt was re-tuned and no adaptation was needed. The second model is
Gemma-3-27B-IT (Table~\ref{tbl:campaignM}), an unrelated family served
identically and approximately matched in scale ($27$\,B against $32$\,B), so
that capacity is a less likely explanation of a difference rather than an
excluded one. (InternVL3 was rejected for this role because its language
model \emph{is} a Qwen2.5 checkpoint---the confound this study exists to
remove.)

\begin{table*}
\caption{The model-generality study: the three deployable arms re-run on a
second VLM family with every prompt, scene, seed, executor and success checker
frozen. Gemma-3-27B-IT and Qwen3-VL-32B-Instruct are two model families
with distinct architectures, tokenizers, chat templates, vision towers and
training recipes, approximately matched in scale ($27$\,B vs.\ $32$\,B).
Cross-model tests are exact McNemar on the 300
paired scenes; per-task Holm correction is over the 15 arm$\times$task tests.
Only \texttt{ours\_vlm} moves: nut-loosen, cap-twist and box-open all lose
Holm-significantly, and the head-to-head against \texttt{moka\_real} on
Gemma-3 is $44/39$, $p = 0.66$.}
\label{tbl:campaignM}
\centering\footnotesize
\setlength{\tabcolsep}{4pt}
\begin{tabular}{@{}lcccccccc@{}}
\toprule
 & \multicolumn{3}{c}{Gemma-3-27B-IT} & \multicolumn{3}{c}{Qwen3-VL-32B} & \multicolumn{2}{c}{cross-model, \texttt{ours\_vlm}} \\
\cmidrule(lr){2-4}\cmidrule(lr){5-7}\cmidrule(lr){8-9}
task & ours\_vlm & moka\_real & rekep\_real & ours\_vlm & moka\_real & rekep\_real & $b/c$ & Holm $p$ \\
\midrule
nut\_loosen & 29/60 & 35/60 & 18/60 & 50/60 & 34/60 & 18/60 & 4/25 & $1.3\times10^{-3}$ \\
cap\_twist & 13/60 & 5/60 & 6/60 & 48/60 & 4/60 & 4/60 & 3/38 & $3.8\times10^{-8}$ \\
rim\_grasp & 55/60 & 53/60 & 37/60 & 58/60 & 58/60 & 25/60 & 2/5 & 1.0 \\
pour & 16/60 & 21/60 & 6/60 & 17/60 & 30/60 & 10/60 & 3/4 & 1.0 \\
box\_open & 7/60 & 1/60 & 8/60 & 32/60 & 10/60 & 12/60 & 2/27 & $2.5\times10^{-5}$ \\
\midrule
pooled & \textbf{120/300} & \textbf{115/300} & \textbf{75/300} & \textbf{205/300} & \textbf{136/300} & \textbf{69/300} & 14/99 & $6.1\times10^{-17}$ \\
\bottomrule
\end{tabular}
\end{table*}

\begin{table*}
\caption{What each of the three questions is worth, on both VLM families
(5 tasks $\times$ 60 scenes per model; accuracies pooled, ranges per task).}
\label{tbl:generalitydiag}
\centering\footnotesize
\setlength{\tabcolsep}{4pt}
\begin{tabular*}{\tblwidth}{@{\extracolsep{\fill}}llcccc@{}}
\toprule
question & model & \begin{tabular}{@{}c@{}}accuracy\\(pooled)\end{tabular} & \begin{tabular}{@{}c@{}}per-task\\range\end{tabular} & \begin{tabular}{@{}c@{}}best constant\\answer\end{tabular} & \begin{tabular}{@{}c@{}}tasks at or\\below it\end{tabular} \\
\midrule
ours: which two marks are the axial endpoints? & Gemma-3-27B & $35/300 = 0.12$ & 0.02--0.28 & 0.09 & 2 of 5 \\
 & Qwen3-VL-32B & $108/300 = 0.36$ & 0.12--0.58 & 0.09 & 0 of 5 \\
\addlinespace
MOKA: which single mark is the grasp point? & Gemma-3-27B & $44/300 = 0.15$ & 0.02--0.25 & $\approx 0.37$ & 5 of 5 \\
 & Qwen3-VL-32B & $62/300 = 0.21$ & 0.03--0.37 & $\approx 0.37$ & 4 of 5 \\
\addlinespace
ReKep: which demo keypoint matches which target? & Gemma-3-27B & $103/296 = 0.35$ & 0.20--0.60 & --- & --- \\
 & Qwen3-VL-32B & $235/590 = 0.40$ & 0.19--0.59 & --- & --- \\
\bottomrule
\end{tabular*}
\par\smallskip
\parbox{\textwidth}{\footnotesize\emph{Notes:} each question is scored
against the strongest \emph{constant} answer available in its own answer
space---the control that matters, since a channel no better than a constant
carries no information. ReKep declares its own pairs, so no constant-answer
control exists for it and its correctness is scored directly ($3$\,cm
mutual-nearest test); Gemma-3 writes a median of 2 constraints where Qwen
wrote 3, hence 296 declared pairs against 590.}
\end{table*}

\emph{The headline head-to-head does not reproduce.} On Gemma-3,
\texttt{ours\_vlm} completes $120/300 = 0.40$ and \texttt{moka\_real}
$115/300 = 0.38$ ($p = 0.66$), and not one of the five per-task
ours-versus-MOKA comparisons survives Holm correction (three did on Qwen3-VL,
and one went the other way): the $23$-point advantage of
Section~\ref{sec:mokareal} is a Qwen3-VL result. What \emph{does} survive is
the ranking over the constraint-authoring arm: \texttt{rekep\_real} scores
$75/300 = 0.25$ and both mark-based arms beat it by a wide, Holm-significant
margin.

\emph{Our arm is the one that moved.} Across the model swap
\texttt{ours\_vlm} falls from $0.68$ to $0.40$ ($p = 6.1\times10^{-17}$),
\texttt{moka\_real} moves from $0.45$ to $0.38$ ($p = 0.014$) and
\texttt{rekep\_real} does not move at all ($0.23 \to 0.25$, $p = 0.60$). Of
the fifteen per-arm, per-task cross-model tests, the only Holm-significant
ones are three of ours, all losses (Table~\ref{tbl:campaignM}).

\emph{The answer-quality diagnostics say why}
(Table~\ref{tbl:generalitydiag}). Our question's pair-set accuracy---does the
model name the oracle's unordered endpoint pair---falls from $0.36$ to
$0.12$, and its margin over the best available \emph{constant} pair answer
collapses from $4\times$ to $1.3\times$; on nut-loosen and box-open our
question is \emph{not} better than a constant answer on Gemma-3, where on
Qwen3-VL that happened on no task, and Gemma-3's answers are measurably more
degenerate---the same positional-prior pathology this article diagnoses in
MOKA, now visible in our own interface. MOKA's failure, by contrast,
\emph{reproduces and worsens}: mark-choice accuracy at or below the best
constant answer on five of five tasks against four of five on Qwen3-VL, with
the same collapse onto a fixed index. ReKep's reproduces unchanged: the same
identity-index error at the same per-pair accuracy ($20$--$60\%$ correct
against $19$--$59\%$) and a statistically identical end-to-end score, from a
median of two authored constraints against Qwen3-VL's three---a
lower-capacity use of the same interface.

\emph{The mechanism runs against us.}
The three tasks whose pair-set accuracy collapsed
are exactly the three whose median object rotation error exploded (up to
$4^{\circ} \to 142^{\circ}$ on cap-twist), and the mapping stage accounts for
$177$ of our $180$ Gemma-3 failures. Our channel degrades with the answer
\emph{because} the answer determines the orientation; MOKA's is flat across
families because its anchor-only mapping barely uses its answer. That
flatness is not robustness---MOKA's accuracy is at or below a constant answer
under both models---but on a model that grounds our question poorly, an
unused channel ties with a corrupted one.

\emph{Format usability.} Every
frozen prompt was usable on Gemma-3 as written: our JSON contract and MOKA's
produced zero parse failures on both models, ReKep's authoring produced $4$
failures in $300$ on Gemma-3 (all semantic index-out-of-range errors, scored
as failures rather than dropped) and $0$ in \texttt{rekep\_real}'s $300$ on
Qwen3-VL, and Gemma-3 parsed
MOKA's high-level planning stage correctly on all five tasks.

\emph{The pre-deployment check.} Our pipeline's success is bounded by the
model's $\phi$ pair-set accuracy and its margin over the best constant pair,
in a way MOKA's is not. Measuring both takes about $60$ queries per task, no
simulator and no robot, and it separated the two models here before a single
rollout was run: a deployment should measure them on its own model before
expecting the success rates of Section~\ref{sec:mokareal}, and should expect
a tie with a mark-based pipeline when the margin is small.

Two families are two points, and we do not read them as generality in either
direction. The defensible statement is that the \emph{baselines'} failure
modes replicated across two unrelated families while our own advantage did
not---neither ``our method is model-agnostic'' nor ``our method only works on
Qwen3-VL'', since its channel still carries information on Gemma-3, just
barely.

\subsection{Symmetry, identifiability margins, and cross-category
transfer}\label{sec:symmetry}

\begin{figure}
  \centering
  \includegraphics[width=\linewidth]{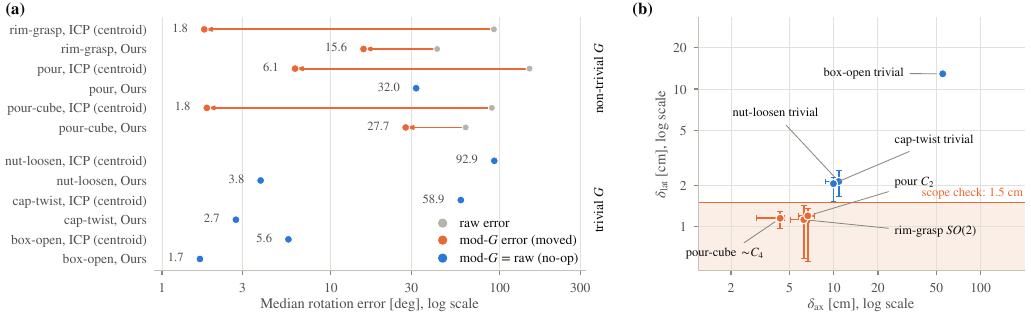}
  \caption{Symmetry correction, measured (Campaign E, 720 re-scored
  Campaign-A rollouts). (a) Median rotation error before (grey) and after
  quotienting by each object's a priori symmetry group $G$, for ICP
  (centroid) and ours; orange $=$ a correction that moves the error, blue $=$
  an exact no-op. (b) Runtime identifiability margins $(\dax, \dlat)$ per
  target scene (median with p10--p90 bars); shading marks the scope check
  $\dlat \gtrsim 1.5$\,cm. The three objects with non-trivial $G$ carry the
  three smallest lateral margins.}
  \label{fig:symmetryfig}
\end{figure}

We re-scored 720 Campaign-A rollouts (Section~\ref{sec:prop2} at scale;
Fig.~\ref{fig:symmetryfig}) with
rotation error modulo each object's a priori symmetry group $G$ (the full
raw-versus-mod-$G$ table is in the evaluation record). For the dense baseline
(\texttt{icp\_centroid}) on the three symmetric objects, raw rotation error
is meaningless and mod-$G$ error is single-digit ($92.4 \to 1.8^{\circ}$ on
the can, $150.2 \to 6.1^{\circ}$ on the elongated box, $89.9 \to 1.8^{\circ}$
on the near-cube, at the median): the apparent error mass lives almost
entirely in the unidentifiable stabilizer direction.

\emph{The same quotient favors the dense baseline over ours.} In the
identifiable subspace that remains,
\texttt{icp\_centroid} is the more accurate estimator on every symmetric
object in the suite, by a factor of five to fifteen: mod-$G$ median rotation
error $1.8^{\circ}$ against our $15.6^{\circ}$ on the can, and $6.1^{\circ}$
against our $32.0^{\circ}$ on the elongated pouring vessel. The explanation is the one the construction
predicts: on a curved symmetric surface the ALK cluster centroids are
view-biased, so a real residual sits in the identifiable subspace, whereas
dense correspondence fits that subspace tightly and puts its entire error
budget into the stabilizer direction. Our four-point anchor buys the
semantically correct branch, not a tighter fit within it, and on rim-grasp,
whose functional is symmetry-invariant, the difference does not surface
($58/60$ against $60/60$). On the trivial-$G$ tasks the correction changes
nothing, and on the two nut tasks ICP's $59$--$93^{\circ}$ medians remain:
the nut rings are only \emph{nearly} symmetric, so there is no stabilizer to
hide in, the error is a genuinely wrong semantic branch, and
\texttt{icp\_centroid} success collapses to 15--16/60. We adopt mod-$G$
reporting wherever $G$ is non-trivial: it repairs the residual overlap
Section~\ref{sec:injection} leaves on the symmetric objects, raising the
separating threshold's balanced accuracy from 0.76 to 0.89 on pour and 0.68
to 0.90 on the cube. Conversely, ALK \emph{commits} to the semantically
anchored branch (identity branch on 59/60 pour rollouts), and out of scope
the commitment itself dissolves: on the near-cube, even oracle-anchored ALK
strands between symmetry basins (35/60 non-identity argmins, mod-$G$ median
$27.7^{\circ}$ vs.\ ICP's $1.8^{\circ}$, success 33/60 vs.\ 60/60)---out of
scope, the discrete questions themselves become ill-posed.

\emph{Runtime margins.} Fig.~\ref{fig:symmetryfig}b reports the
$(\dax, \dlat)$ margins of Section~\ref{sec:prop2}, measured from the ALK
quadruples already computed in every rollout (the per-object table is in the
evaluation record). The margins are never exactly zero---what fails on
symmetric objects is the well-posedness of the anchor \emph{selection}, whose
direction under the stabilizer is arbitrary, not the margin magnitude---but
their magnitude still flags the degenerate regime: the three symmetric
objects carry the three smallest lateral margins (median 1.13--1.20\,cm
against 2.06--12.90\,cm for the trivial-$G$ objects), so the runtime check
``$\dlat \gtrsim 1.5$\,cm'' separates the six benchmark objects along their
true symmetry classes and the scope limitation is checkable before
executing.

\emph{Cross-category transfer.} The controlled form of the hardware
cross-object stress test (Section~\ref{sec:real}) retargets the demonstration
of one nut category onto the other category's scenes ($N=30$ paired seeds per
direction; the two nuts carry an identical handle bar, so the correspondence
is semantically well defined both ways). The drop is direction-consistent and
significant pooled: $47/60 = 0.78$ cross vs.\ $57/60 = 0.95$ within-category
(Fisher $p = 0.014$), with the contact-rich precision skill degrading more
(twist $-0.20$) than gross transport (lift $-0.13$). The \emph{mapping
stage is not what degrades}: cross-category rotation error is median
$4.0^{\circ}$ with 0/120 perception- or mapping-stage failures; every added
failure is execution-stage and attributable to the geometry difference. The
simulated $0.78$ is therefore the \emph{lower-bound geometric transfer cost}
of the retargeting stage alone; on the real robot a cross-category detector
or VLM also misidentifies parts, and that cost composes on top. The
composition does not reach the hardware number. By the mixture
\eqref{eq:mixture}, no
cross-category discrete error rate takes the simulated system below the
rim-excluded $P(s\mid\mathrm{wrong}) = 0.47$ of
Section~\ref{sec:realvlm}---a within-category conditional, assumed here to
carry across the boundary---so the $0.3$
the physical cross-category test reaches (Section~\ref{sec:real}) is still
out of reach of this composition, and the residual---segmentation on a real
sensor, depth quality, hand--eye calibration---is not measured anywhere in
this benchmark. The adaptive stage is a verified no-op here (trigger rate
0/120, outcomes bit-identical).

\section{Real-robot study}\label{sec:real}

The pipeline runs here on a physical arm across the five contact-rich tasks
the simulation benchmark mirrors: a demonstration that the system works on
hardware, not the source of the statistical claims
(Section~\ref{sec:reallimits}). It ran with \emph{fixed} registration
bounds; the conditioning-adaptive stage postdates this campaign
(Section~\ref{sec:adaptive}).

\subsection{Setup, tasks and baselines}\label{sec:realsetup}

\begin{figure}
  \centering
  \includegraphics{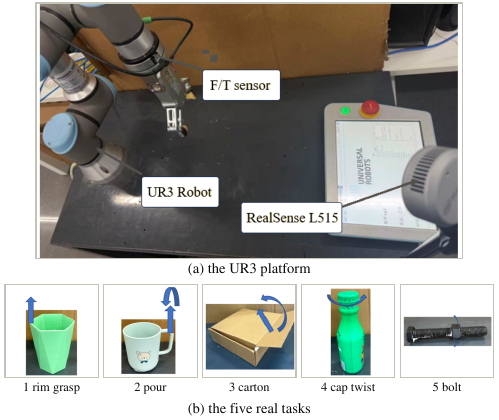}
  \caption{Real-robot setup and task suite. (a) The UR3 platform: RG2
  gripper, RealSense L515 RGB-D camera, wrist force/torque sensor, fixed
  hand--eye calibration.
  (b) The five contact-rich tasks with the demonstrated motion overlaid, in
  order of increasing precision demand; ten rollouts per task, success rates
  in Table~\ref{tbl:realrobot}.}
  \label{fig:platform}
\end{figure}

\emph{Platform.} All experiments use a UR3 arm with an OnRobot RG2
parallel-jaw gripper, an Intel RealSense L515 RGB-D camera, and a 6-axis
wrist F/T sensor (Fig.~\ref{fig:platform}); a fixed hand--eye calibration
expresses all keypoints in the robot base frame. The discrete questions are
answered here by GPT-5.2 through its public API---a different model from the
open ones the simulation study deploys (Section~\ref{sec:realvlm}), so the
two sets of rates are not to be read against each other. Low-specularity
bolts are used in the bolt-loosening task.

\emph{Tasks and protocol.} Five tasks span increasing precision and contact
sensitivity: rim grasping, angle-constrained pouring, carton opening,
bottle-cap twisting, and bolt loosening. Each task is run ten times with
freely randomized object placement and orientation; for the two twisting
tasks, \emph{contact engagement success} is logged to separate alignment
failures from contact-dynamics failures.

\emph{Baselines and ablations.} \emph{Geometry baseline (Mask+ICP):} ICP
aligns masked point clouds and the resulting transform retargets the
demonstrated waypoints. No VLM-based baseline is run on hardware: the
comparison against mark-based and constraint-authoring methods is made in
simulation with a real VLM at 60 paired seeds per task
(Section~\ref{sec:realvlm}), because ten hardware
rollouts per cell cannot support it (Section~\ref{sec:reallimits}).
\emph{Ablations:} \emph{w/o Registration}---closed-form ALK alignment only;
\emph{w/o Compliance}---pure position tracking.

\subsection{Results}

\begin{figure}
  \centering
  \includegraphics[width=\linewidth]{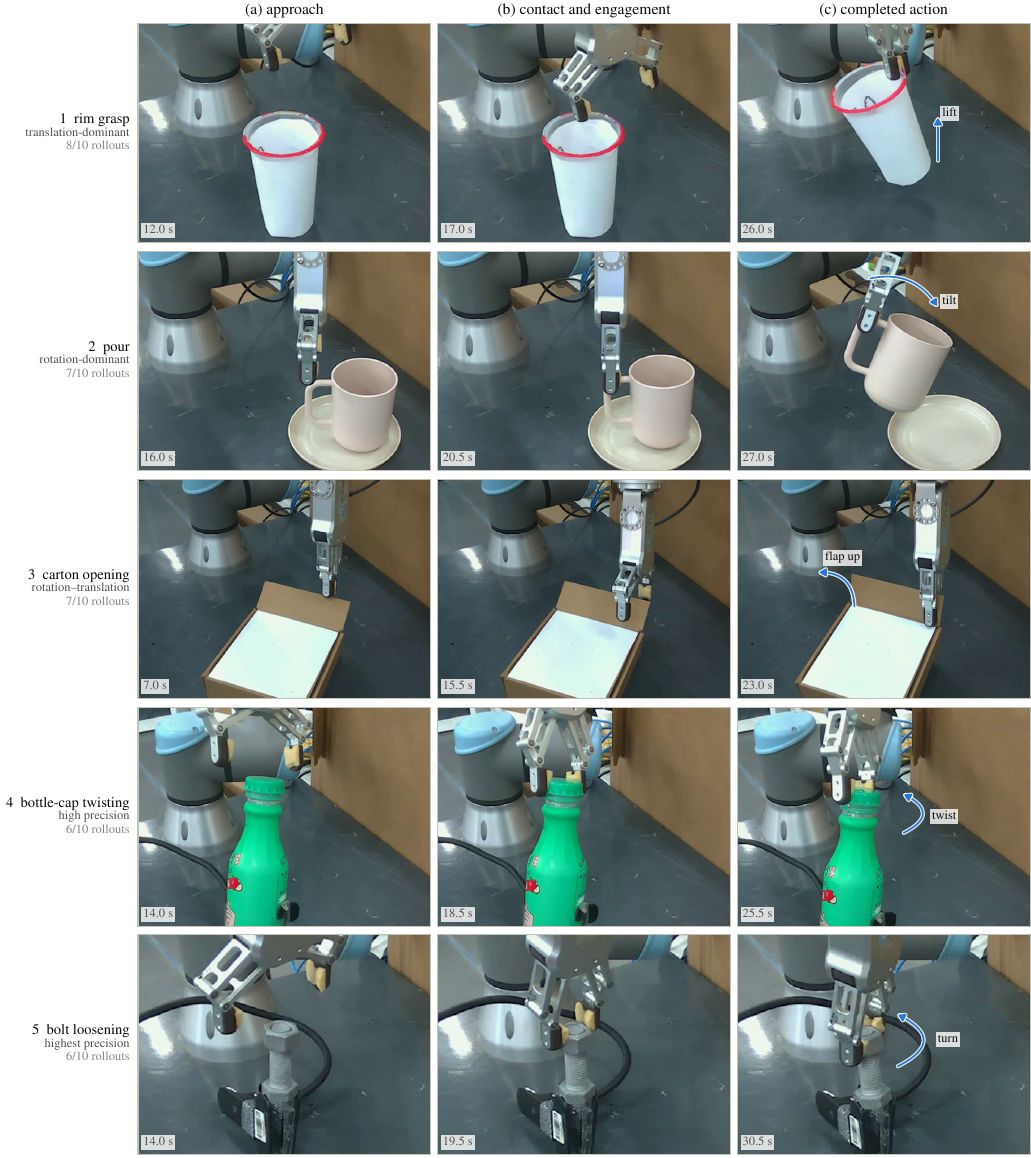}
  \caption{The five contact-rich tasks executing on the UR3, one rollout
  each: (a) approach, (b) contact and engagement, (c) completed action.}
  \label{fig:tasks5}
\end{figure}

\begin{table}
\caption{Real-robot success rate (10 rollouts per task; Wilson 95\% CI for
the full system). The two ablations and the geometry-only Mask+ICP baseline
are the only comparison arms run on hardware
(Section~\ref{sec:realsetup}).}
\label{tbl:realrobot}
\footnotesize
\setlength{\tabcolsep}{4pt}
\begin{tabular*}{\tblwidth}{@{\extracolsep{\fill}}lcccc@{}}
\toprule
Task & Ours (95\% CI) & w/o Reg. & w/o Comp. & ICP \\
\midrule
Rim grasp      & 8/10 [.49,.94] & 7/10 & 8/10 & 5/10 \\
Pour           & 7/10 [.40,.89] & 5/10 & 7/10 & 6/10 \\
Bottle cap     & 6/10 [.31,.83] & 3/10 & 6/10 & 6/10 \\
Open box       & 7/10 [.40,.89] & 4/10 & 5/10 & 3/10 \\
Loosen bolt    & 6/10 [.31,.83] & 4/10 & 5/10 & 0/10 \\
\midrule
Mean           & \textbf{0.68}  & 0.46 & 0.62 & 0.40 \\
\bottomrule
\end{tabular*}
\end{table}

Table~\ref{tbl:realrobot} reports end-to-end success rates
(Fig.~\ref{fig:tasks5} shows one rollout of each task). The two ablations
cost success in different places: removing registration costs three rollouts
each on bottle-cap twisting and carton opening, two each on pouring and bolt
loosening and one on rim grasping, while removing compliance costs nothing
outside carton opening ($-2$) and bolt loosening ($-1$), consistent with
admittance control absorbing axis misalignment during contact. The geometry-only Mask+ICP
baseline takes $3/10$ on carton opening and $0/10$ on bolt loosening,
converging to a wrong symmetry branch---the failure the benchmark measures at
scale on its nut analogues ($14$--$20/60$, Sections~\ref{sec:campaignA}
and~\ref{sec:symmetry}); on the benchmark's door task ICP does not show it
($41/60$).

The per-task pattern carries more than the pooled mean does, and the pooled
gap is not evidence about the representation: the baseline ran as pure
position tracking while the full system ran under admittance control, so the
$0.68$-versus-$0.40$ contrast confounds the representation with the
controller. The matched-control comparison is the \emph{w/o Compliance}
column---our representation under the baseline's control regime---which
scores $0.62$, still above the baseline and $0.06$ below the full system, a
three-rollout difference this campaign cannot resolve
(Section~\ref{sec:reallimits}). So the hardware supports the ordering as a
pilot observation only; the comparison where executor, controller and scenes
are matched is made in simulation
(Sections~\ref{sec:realvlm}--\ref{sec:generality}).

\subsubsection{Contact engagement}
Among 20 rollouts on the bottle-cap and bolt tasks, contact engagement
success was 17/20 for the full system, 13/20 for w/o Registration, and 14/20
for w/o Compliance; the 3 full-system engagement failures are execution-phase
contact dynamics, not alignment failures.

\subsubsection{Failure mode analysis}
Of 16 failures across 50 rollouts: \emph{VLM discrete error}
(5/16)---orientation errors beyond downstream recovery; \emph{geometric
alignment residual} (8/16)---qualitatively correct pose but positional error
exceeding task tolerance, concentrated in the bottle-cap and bolt tasks and
increased by the w/o-Registration ablation; \emph{execution-phase contact
failure} (3/16)---adequate alignment but slip or jam, not addressable by
perception improvement alone. The three categories map onto the three
pipeline stages without overlap; Section~\ref{sec:injection} tests the same
structure at scale.

\subsubsection{Cross-object stress test}
To probe the boundary of the stated scope (single-object,
within-category), we retarget a drink-bottle demonstration to a bolt/nut
scene. End-to-end success drops to $3/10$: the alignment stays plausible but
the retarget does not survive the category change.
Section~\ref{sec:symmetry} isolates the geometric part of that cost in
simulation ($0.78$ cross-category against $0.95$ within) and finds it too
small on its own to reach $0.3$, leaving segmentation on a real sensor,
depth quality and hand--eye calibration as the remainder.

\subsubsection{Hyperparameter sensitivity}
$k{=}8$ clusters balance spatial resolution and VLM discriminability, and on
the proposal-fallback path $N_p{=}60$ SAM proposals reliably include a
bolt-covering proposal. With the \emph{fixed}-bound registration used on
hardware, uniformly wider bounds provided no improvement; the selective
widening of Section~\ref{sec:adaptive} is evaluated in simulation
(Section~\ref{sec:adaptive-results}).

\subsection{Limitations of the hardware study}\label{sec:reallimits}

With ten rollouts per task and method, the hardware campaign cannot
statistically separate the methods, so its comparisons are reported
descriptively and every significance claim in this article rests on the
simulation benchmark of Section~\ref{sec:sim}. Outcomes were scored at
execution time from a single camera viewpoint, with contact engagement
logged separately for the two twisting tasks. The cross-object stress test
is a single probe, and the compliance ablation differs from the full system
by three rollouts over fifty trials, so the role of compliance is treated as
a qualitative engineering observation rather than an established effect.

\subsection{Reconciling the real-robot and simulated
evaluations}\label{sec:realsim}

The two studies measure the same pipeline under different sensing, control
and model regimes, so their absolute success rates are not comparable: the
hardware mean is $0.68$ with GPT-5.2 answering the discrete questions,
against $0.81$ in simulation under oracle answers and $0.68$ with an open
model answering them (Section~\ref{sec:mokareal}); none of the three
predicts another. The per-task difficulty profiles also differ---simulation
is easier on the two precision-critical tasks, harder on pour, comparable on
box-open---because the benchmark redistributes difficulty away from
perception and calibration.

What carries over is the ordering of the methods and the mechanism behind
it. Our system beats the geometry-only baseline in both regimes ($0.68$
vs.\ $0.40$ on the robot; in simulation $0.81$ vs.\ $0.53$ under oracle
answers and $0.68$ vs.\ $0.53$ with the deployed open model), and the
dominant ICP failure is the same in both: drift to a wrong symmetry branch.
The mark-based and constraint-authoring baselines are compared in
simulation only (Section~\ref{sec:realvlm}).

One comparison diverges in magnitude: removing registration costs $0.22$
on hardware but only $0.04$ in the clean benchmark, where the difference is
not significant. The sensor-noise study locates the registration benefit in
mask quality rather than depth noise (Section~\ref{sec:noise}), and hardware
segmentation on metal and printed carton---even with the low-specularity
bolts of Section~\ref{sec:realsetup}---is worse than the erosion the
benchmark simulates, so the larger hardware effect is consistent with that
mechanism.

\section{Discussion}\label{sec:discussion}

\paragraph{What the decoupling claim means.} A wrong discrete choice
propagates into the executed motion, so what we claim is \emph{conditional}
decoupling (Section~\ref{sec:prop1}), supported by three measurements in
Section~\ref{sec:sim}: given the discrete assignment the continuous stage is
deterministic, with error confined to $B$ and governed by the
configuration's conditioning; the two failure modes are separable from error
magnitude alone wherever the stabilizer is trivial; and success conditioned
on a correct assignment is the same whether the assignment comes from an
oracle or a real VLM. Decoupling in this sense needs more than the
bounded-selection interface, which is MOKA's design: it needs the selected
indices to determine the full continuous solution in closed form, which a
mark selection fixing a point and a direction does not. The property cuts
both ways: a channel that carries all of the semantics fails completely when
the model answering it is not grounded (Section~\ref{sec:generality}); the
compensating side is that it makes the relevant quantity a single measurable
number.

\paragraph{Scope as checkable conditions.} The identifiability conditions of
Section~\ref{sec:prop2} convert the method's assumptions into quantities the
system measures at runtime: the $(\dax, \dlat)$ margins separate in-scope
from out-of-scope objects on our benchmark, with the cut point read off the
same six objects, as for $\tau_\sigma$, and the near-cube experiment shows
what out-of-scope failure looks like. Within scope, the conditioning-adaptive
registration detects an unreliable initialization and widens the search along
the one direction the perturbation scaling leaves free---so far in simulation
only.

\paragraph{Role of compliance.} On rotation-dominant tasks, residual axis
misalignment generates reaction torques that, without compliance, cause
jamming or disengagement; the virtual damping absorbs them, and on
translation-dominant tasks the same response corrects approach-phase
offsets.

\paragraph{Relation to VLA policies.} A finetuned generalist policy such as
$\pi_{0.5}$ \citep{black2025pi05} and our pipeline sit at opposite ends of
one trade-off (Section~\ref{sec:related}): the VLA amortizes many tasks into
one policy at the cost of demonstrations and training, ours spends zero
training and one demonstration per skill and returns an interpretable rigid
map with runtime-checkable scope conditions. For one-off industrial
reconfiguration the second operating point is often the relevant one; we
claim a better precision-per-demonstration operating point within our stated
scope, not task coverage comparable to a VLA, and a VLA could in principle
consume our discrete interface as a semantic front-end.

\paragraph{What the two model families changed.} Two of the three findings
replicated on both families we tested: neither the mark-selection question
nor the constraint-authoring question is usefully answerable by either, with
the same failure mode both times---replication, though not
model-independence. The third is model-dependent: the representation
argument for our question holds whoever answers it, but converting it into a
deployable advantage needs a model that grounds the question, and only one of
the two families does. Hence the offline pre-deployment check of
Section~\ref{sec:generality}, which separated these two models before any
rollout.

\paragraph{Limitations.} (1) With oracle discrete answers and adaptive
registration, most of the residual failures in the per-rollout
record are execution-stage (grasp slips, post-action contact dynamics);
perception-side improvements will not remove these.
(2) The $180^{\circ}$ flip on $C_2$-symmetric objects is unresolved
\emph{by design}: geometry cannot decide a stabilizer direction
(Section~\ref{sec:prop2}), our single-image protocol pins $\phi_3$
(Section~\ref{sec:vlm}), and a demonstration-conditioned two-image query is
the natural extension; the measured cost is that with a real VLM the induced
map flips on about half the pour seeds and the mark-based baseline wins that
task outright (Section~\ref{sec:mokareal}). Relatedly, on symmetric objects
our advantage is confined to the branch: mod-$G$, dense centroid-initialized
ICP estimates the identifiable part of the pose five to fifteen times more
accurately than the ALK anchor (Section~\ref{sec:symmetry}); choosing the
right branch and fitting it tightly are separable problems, and this article
only solves the first.
(3) The simulator does not model the admittance controller---its executor is
an operational-space controller (Section~\ref{sec:benchdesign})---so no
simulated result speaks to compliance, and our real-robot evidence for it
remains the underpowered ablation of Section~\ref{sec:real}. (4) The
conditioning-adaptive registration is validated in simulation only, and its
thresholds are calibrated on the same five demonstration objects they are
evaluated on, with modest margins; a sixth object landing inside the
calibration gap would require re-deriving them. (5) Our end-to-end advantage
over the mark-based baseline is significant with Qwen3-VL-32B and absent with
Gemma-3-27B; with two families tested we can neither claim model-agnosticism
nor predict which further families will ground the question
(Section~\ref{sec:generality}); the real-VLM classification study covers four
of five tasks, and the $\phi_3$ bit was pinned by prompt
(Section~\ref{sec:vlm}). (6) The demonstration-side discrete annotation is a
single point of failure; it is queried once per task and verified by a human
offline. (7) Four of the
simulated baselines are upper bounds rather than systems
(Section~\ref{sec:benchdesign}), and under that advantage two of them rank
above us pooled---we place third; the relational-constraint ceiling likewise
matches our real-VLM pipeline given oracle correspondences and beats us on
pour. Our advantage is that our discrete question is answerable, not that our
geometry is more expressive (Section~\ref{sec:rekepreal}). (8) Depth quality
remains a shared hardware constraint: specular surfaces require mitigation at
the sensor or illumination level, and Section~\ref{sec:noise} shows it is the
ALK correspondence channel, not the depth channel, that degrades under poor
segmentation.

\section{Conclusion}\label{sec:conclusion}

We presented a pipeline for one-shot retargeting of contact-rich
manipulation skills that hands a vision--language model only the discrete
questions and solves the continuous alignment in closed form from four
keypoints derived from the masked RGB-D cloud, refined by a deterministic
bounded registration and executed under admittance control. The transferable
point is not the bounded interface, which mark-based visual prompting already
established, but which question is posed through it. Of the three questions
measured here on two VLM families, ours is the only one whose answer
determines a full 6-DoF frame directly: two endpoint indices fix one, whereas
a selected grasp mark plus a function mark fix a point and a
direction---quantized to the candidate set, with the roll about it
undetermined. A relational-constraint program is at least as expressive
(Section~\ref{sec:rekepreal}), but neither family populates one with reliably
correct cross-scene correspondences ($19$--$60\%$ of asserted pairs). That is
a statement about the representations; deployed, the mark interface's
orientation channel is answered no better than chance with Qwen3-VL-32B, and
its mark selection is at or below the best constant answer on four of five
tasks with that model and on five of five with Gemma-3-27B---replication, not
model-independence.

Our own advantage is not a claim of that kind: whether a VLM can answer the
endpoint question decides whether the representation converts. With
Qwen3-VL-32B it converts, worth $+23$ points pooled over the mark-based MOKA
baseline and $+45$ over the constraint-authoring one, with one task, pour,
lost outright to the mark-based baseline and, given oracle correspondences,
to the constraint-authoring representation; with Gemma-3-27B it does not, and
we tie with the mark interface. What generalizes is the test: the accuracy with which
a model names the endpoint pair, and its margin over the best constant
answer, is measurable offline from about $60$ queries per task, and it
separated these two models before a rollout was run.

Bounded selection also makes the model's errors countable and injectable at a
controlled rate, and the conditioning number that governs the closed form's
perturbation scaling is computable at runtime from the demonstration alone;
when the margins or the conditioning put a scene out of scope, the system
reports it before executing. One limit is structural: no discrete question
can resolve a continuous stabilizer direction. The other belongs to the
deployed protocol---the lateral-swap bit is pinned by prompt here because a
single target image cannot determine it. Real-robot validation of the
conditioning-adaptive stage, a demonstration-conditioned two-image query for
the symmetry order, and multi-view and multi-object extensions remain open.

\section*{Declaration of competing interest}
The authors declare that they have no known competing financial interests or
personal relationships that could have appeared to influence the work reported
in this paper.

\section*{Funding}
This research did not receive any specific grant from funding agencies in the
public, commercial, or not-for-profit sectors.

\section*{Data availability}
The code released at \releaseurl\ is the complete simulation study: the five
task environments and their success checkers, the scene-pair generator, the
method, ablation and baseline implementations, the campaign drivers, and the
statistics and table generators; it runs headless with no GPU, API key or
dataset download. Scene pairs are a deterministic function of their seed. The
per-rollout evaluation records behind every table and the verbatim prompts
and stored query records for both model families will be released on
acceptance. Data from the
physical-robot experiments (Section~\ref{sec:real}) are available from the
corresponding author on request.

\bibliographystyle{cas-model2-names}
\bibliography{refs}

\end{document}